\documentclass[11pt,twocolumn]{article}
\usepackage[T1]{fontenc}
\usepackage{mathptmx}
\usepackage[scaled=.91]{helvet}
\usepackage{courier}
\usepackage[a4paper,textwidth=469bp,top=23mm,bottom=23.5mm,columnsep=17bp,headheight=14pt,headsep=7pt,footskip=23pt]{geometry}
\usepackage{amsmath,amssymb,booktabs,multirow,array,graphicx,xcolor}
\usepackage{microtype}
\usepackage[round,authoryear]{natbib}
\usepackage{titlesec,caption}
\usepackage[hyphens]{url}
\usepackage{hyperref}
\definecolor{ink}{HTML}{121212}
\definecolor{ocean}{HTML}{164692}
\definecolor{ash}{HTML}{51697E}
\definecolor{wire}{HTML}{9AAFB9}
\definecolor{burnt}{HTML}{A84D22}
\hypersetup{colorlinks=true,citecolor=ocean,linkcolor=ocean,urlcolor=ocean,
pdftitle={How Often Should ASR Systems Refresh Their Vocabulary?},
pdfauthor={Guanzheng Wei, Ziyi Zhao},pdfsubject={Catalog refresh and contextual automatic speech recognition}}
\titleformat{\section}{\large\bfseries\color{ink}}{\thesection}{.6em}{}
\titleformat{\subsection}{\normalsize\bfseries\color{ink}}{\thesubsection}{.6em}{}
\titlespacing*{\section}{0pt}{9pt plus 2pt minus 1pt}{4pt}
\titlespacing*{\subsection}{0pt}{7pt plus 2pt minus 1pt}{3pt}
\newenvironment{points}{\begin{list}{\textbullet}{\setlength{\leftmargin}{1.32em}\setlength{\itemsep}{2pt}\setlength{\parsep}{0pt}\setlength{\topsep}{4pt}}}{\end{list}}
\newcommand{\tablefont}{\fontsize{8.9}{10.5}\selectfont\setlength{\tabcolsep}{2.8pt}}

\renewcommand{\arraystretch}{1.05}
\newcommand{\term}[1]{\textsf{#1}}
\newcommand{\lead}[1]{\par\smallskip\noindent\textbf{#1.}\enspace}
\newcommand{\questionhead}[1]{\par\smallskip\noindent\textbf{#1}\enspace}
\newcommand{\best}[1]{\textbf{\color{ocean}#1}}

\newcommand{\na}{\textemdash}
\newcommand{\fig}[1]{Fig.~\ref{#1}}
\newcommand{\tab}[1]{Table~\ref{#1}}
\newcommand{\secref}[1]{Sec.~\ref{#1}}
\newcommand{\pp}{\,pp}
\begin{document}
\twocolumn[{\begin{@twocolumnfalse}
\centering
{\fontsize{16.85}{19.7}\selectfont\bfseries
How Often Should ASR Systems Refresh Their Vocabulary?\\[2pt]
Evidence from Emerging Names and Repeated Rare Words\par}
\vspace{12pt}
{\normalsize\bfseries Guanzheng Wei$^{1,\dagger}$ \quad Ziyi Zhao$^{2,\dagger}$}\par
\vspace{3pt}
{\small $^1$Southwest University \qquad $^2$University of Chinese Academy of Social Sciences}\par
\vspace{2pt}
{\footnotesize\texttt{wgz021228@email.swu.edu.cn} \qquad \texttt{s20241040534@ucass.edu.cn}}\par
\vspace{2pt}
{\footnotesize\itshape $^\dagger$These authors contributed equally. \quad Research preprint \quad December 2026}\par
\vspace{12pt}
\includegraphics[width=\textwidth]{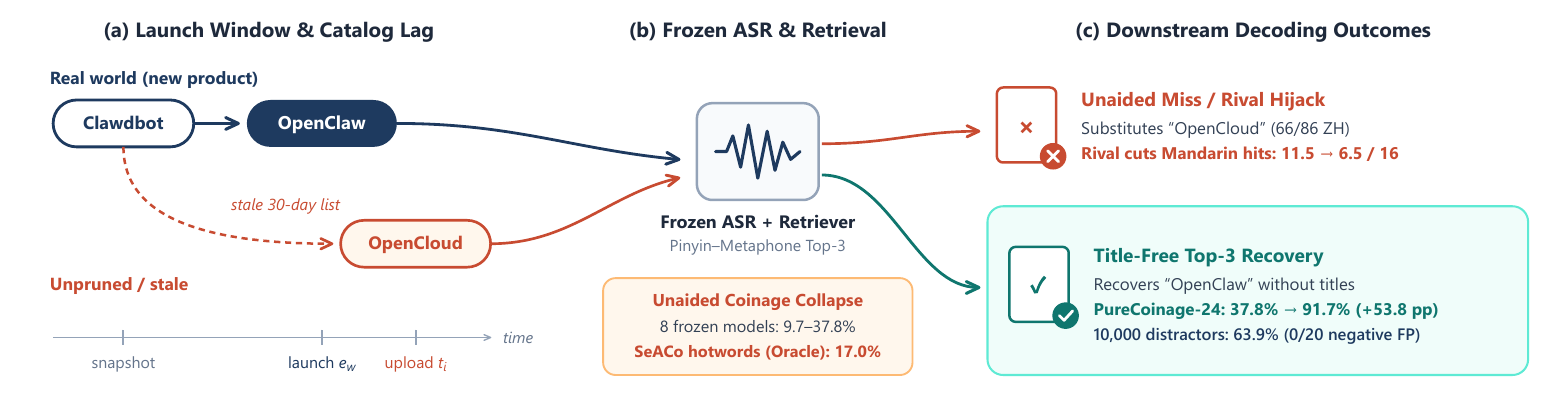}\par
\captionof{figure}{\textbf{End-to-end mechanism from launch-window catalog lag to emerging-name recovery.} (a)~Between an entity's public evidence date $e_w$ (\term{OpenClaw}) and clip upload day $t_i$, a stale 30-day list omits the new name and retains phonetically close rivals (\term{OpenCloud}). (b)~Without external spellings, all eight frozen ASR models collapse to 9.7--37.8\% on \textsc{PureCoinage-24} (and dedicated \textsc{SeACo-Paraformer} hotwords reach only 17.0\%). (c)~Stale or rival-polluted lists trigger \term{OpenCloud} substitutions (cutting Mandarin hits from 11.5 to 6.5/16), whereas title-free pinyin--Metaphone Top-3 retrieval lifts Qwen3-ASR-1.7B to 91.7\% ($+53.8$\pp{}) and retains 63.9\% at 10,000 distractors with 0/20 negative false positives.}\label{f:design}
\vspace{12pt}
\end{@twocolumnfalse}}]
\thispagestyle{plain}
\phantomsection\pdfbookmark[1]{Abstract}{abstract}
{\centering\bfseries Abstract\par}
\vspace{4pt}
\begingroup\small\noindent
How often does a frozen speech recognizer reproduce an emerging name, and when does an external vocabulary update help? We evaluate eight frozen ASR models spanning five architectures and four release eras (2023--2026)---Whisper-large-v3, SeACo-Paraformer, SenseVoiceSmall, Whisper-v3-turbo, GLM-ASR-Nano-2512, FireRedASR2-AED, and Qwen3-ASR-0.6B/1.7B---across 119 dated review clips (Horizon~49), a 159-clip breadth extension (Breadth~84, 52 families), and a strictly vetted opaque-coinage benchmark (\textsc{PureCoinage-24}, 24 late-2024--2026 coinages and non-serial novel product compounds, 41 positives, 20 negatives). After context-free Mandarin numeral normalization, all six autoregressive models converge into a narrow 45--51\% unaided recall ceiling on Public~57 (and 28--35\% on the post-cutoff OpenClaw family), while non-autoregressive models trail at 24--32\%. Once serial versions, letter acronyms, Mandarin homophones, and standalone mature brands are removed in \textsc{PureCoinage-24}, unaided recall collapses across all eight models to 9.7--37.8\% with zero numeral-ITN lift. Holding external prompts to three title-free slots per clip, daily catalog refresh raises Qwen3-ASR-1.7B recall on Horizon~49 from 79.2\% to 90.0\% relative to a 30-day schedule ($+10.8$\pp{}), with gains concentrated in the launch window. Without video titles, pinyin--Metaphone Top-3 retrieval lifts Qwen3-ASR-1.7B macro recall from 45.9\% to 85.9\% on Breadth~84 ($+45.3$\pp{} family-weighted, 0/28 negative false positives), degrading gracefully to 71.6\% ($+32.9$\pp{}, 0/28 FP) under a 51$\times$ catalog expansion to 10,000 distractors; on \textsc{PureCoinage-24}, the same title-free retriever surges Qwen3-ASR-1.7B to 91.7\% ($+53.8$\pp{} [35.1, 71.9]) and 0.6B to 86.5\% ($+58.0$\pp{}) with 0/20 false positives (63.9\% at $|C|=10{,}000$), outperforming dedicated non-autoregressive hotword biasing (\textsc{SeACo-Paraformer}, 17.0\% even with oracle hotwords) by $>74$\pp{}. Across 5,559 audiobook utterances and held-out LoRA adapter runs, reliable external lexicons consistently outperform both self-predicted transcript histories and lightweight parameter updates.

\par\endgroup
\section{Introduction}
When a technology reviewer speaks the 2026 AI agent name \term{OpenClaw}, frozen speech recognizers routinely output \term{OpenCloud}---an existing, phonetically close brand---causing exact-string search and entity indexing to fail completely (\fig{f:design}). A second decode supplied with a compact, title-free external candidate list recovers the canonical spelling, yet leaving the phonetic rival \term{OpenCloud} in the same prompt can still hijack decoding. For production ASR systems operating on rapidly evolving product, software, and media streams, this failure poses a concrete engineering question: \emph{what lexical information should a system update, how should candidates be retrieved, and how frequently must the catalog refresh?}

Answering this question requires disentangling several phenomena that aggregate word error rate (WER) conflates. A newly announced product can reuse familiar words or serial version numbers, whereas an opaque coinage may fail purely because of numeral formatting, an ambiguous acoustic realization, or a stronger phonetic competitor sitting in the same prompt. We therefore separate two empirical questions: \emph{first}, how often frozen recognizers reproduce emerging names on an unaided encounter across architectures and release eras; and \emph{second}, how external spelling access---governed by calendar eligibility, metadata availability, or title-free phonetic retrieval---alters recognition accuracy and catalog error rates. Rather than assuming access to proprietary pretraining inventories, we define catalog eligibility operationally through dated public evidence.

As \fig{f:design} illustrates, adding a newly eligible name is only half the problem: a single phonetically stronger neighbor sitting in the same prompt can undo much of the gain. Separating catalog availability from competitor interference requires systematic multi-benchmark evaluation. We organize the study into four integrated parts:
\begin{points}
\item \textbf{Part~I — Refresh cadence and unaided baselines} (\secref{s:before}): On the 49-name dated review panel (\textbf{Horizon~49}), we measure unaided recognition, title-span recovery, and four calendar refresh schedules ($P\in\{1,7,30,90\}$ days) at matched candidate budgets.
\item \textbf{Part~II — Cross-architecture generalization, title-free retrieval, and \textsc{PureCoinage-24}} (\secref{s:breadth}): We benchmark eight frozen recognizers spanning five architectures (Whisper Enc-Dec, Non-AR CTC/SANM, Dedicated Contextual Paraformer, Conformer-AED, and two Audio-LLM families) and four release eras (2023--2026) across \textbf{Breadth~84}, a 51$\times$ catalog scaling stress test ($|C|\in\{196, 500, 2\text{k}, 10\text{k}\}$), dedicated hotword biasing (\textsc{SeACo-Paraformer}), the confound-free \textbf{\textsc{PureCoinage-24}} benchmark, and a weak-title Chinese archive.
\item \textbf{Part~III — Mechanism disentanglement} (\secref{s:controlled}): Using controlled synthetic pairs, single-project competitor swaps (\term{OpenClaw}/\term{Clawdbot}/\term{Moltbot}), and L2-ARCTIC phonetic annotations, we isolate candidate removal, phonetic rivalry, compositional priming, and L2 phone deviations.
\item \textbf{Part~IV — External lexicons vs.\ parameter updates and streaming history} (\secref{s:duo}): We contrast lightweight LoRA adapters on held-out voices (\term{iPhone Duo}) and reference versus self-predicted chapter histories across 5,559 LibriSpeech utterances.
\end{points}

\lead{Unified scoring glossary}
Throughout the paper we distinguish four nested target-match criteria: \emph{Exact} (literal registered string after NFKC normalization with Latin alphanumeric boundaries), \emph{Folded} (case- and separator-insensitive, retaining digits), \emph{Folded + ITN} (applying symmetric bilingual Mandarin/English spoken-numeral normalization, e.g., Mandarin \emph{qi} and English \term{seven} mapped to \term{7}, prior to folded matching without catalog access), and \emph{Alias} (additionally permitting pre-registered spoken variants). Whole-catalog precision--recall balance is tracked via $\mathrm{KER}_C$ (Eq.~\ref{eq:ker}), and general transcript fidelity via Mandarin MER and English WER.

Two empirical contrasts anchor the analysis. Under daily refresh on Horizon~49, both Qwen3-ASR sizes recognize 72 of the 80 designated positives, yet they share 67 hits and differ by 29 exact spellings. On LibriSpeech, Qwen3-ASR-1.7B recovers substantially more recurring rare words from corrected reference histories than from its own prior predictions. Evaluating only permissive recall, or silently assuming error-free history, conceals these operational tradeoffs.

\section{Related work}
\lead{Unseen and rare words}
Prior studies typically define unseen or rare words against a known training corpus, synthesizing adaptation examples~\citep{zheng2021}, targeting words outside LibriSpeech~\citep{qu2023}, or stratifying performance by training frequency~\citep{fox2022}. Because modern foundation ASR models rarely expose complete training vocabularies, we instead separate the date of a recorded mention, the date an external lookup system can supply the spelling, and the first sampled encounter. For whole-catalog precision and recall, we adapt the phrase-counting framework of KeyASRBench~\citep{wei2026} to track both present and absent entries across every clip.

\lead{When to update}
Dated text sources have long been used to recover proper names in broadcast news, including French news~\citep{sheikh2016} and daily lexical and language-model updates over 300 days of Czech broadcasts~\citep{cerva2020}. Complementary work on continual acquisition examines retention after prompts are withdrawn~\citep{huber2025} and repeated exposure to unlabeled speech~\citep{wang2026}. Our calendar intervention holds checkpoint parameters strictly frozen and shifts the date at which a curated string becomes retrievable, isolating the marginal value of catalog freshness.

\lead{Where candidates come from}
Metadata such as video titles can guide contextual transducers~\citep{jain2020} and speech language models~\citep{poncelet2026}, while title-free pipelines combine pinyin with semantics~\citep{hua2026}, re-rank candidates post-decoding~\citep{nema2026}, or selectively re-decode probable errors via phonetic retrieval~\citep{yamashita2026}. Because context size and candidate ordering strongly influence prompting~\citep{huber2026}, benchmarking frameworks such as \textsc{cbias}~\citep{cbias2026} evaluate keyword gains alongside general transcript regressions. We extend this line of work by varying candidate provenance, catalog scale, and refresh cadence across five independent ASR architectures, and by quantifying error propagation when streaming systems feed back self-predicted histories.

\section{Data, benchmarks, and experimental design}\label{s:data}
\begin{table*}[t]
\centering\tablefont
\begin{tabular*}{\linewidth}{@{\extracolsep{\fill}}l>{\raggedright\arraybackslash}p{90bp}>{\raggedright\arraybackslash}p{100bp}>{\raggedright\arraybackslash}p{108bp}>{\raggedright\arraybackslash}p{88bp}@{}}
\toprule
Collection & Sampling and scale & Unit of evaluation & Source of candidate text & Primary analytical role\\
\midrule
Horizon~49 & 119 clips from 84 public videos & 80 positives, 39 related negatives, 86 mentions & Dated catalog or automatic title spans & Calendar refresh cadence and launch-window lag \\
\addlinespace[3pt]
Breadth~84 & 94 public and 65 archive clips & 131 positives across 84 names (52 families), 28 controls & Title-free catalog (196--10k), 8-name lists, or raw titles & Cross-architecture ceiling, ITN, and 51$\times$ catalog scaling \\
\addlinespace[3pt]
PureCoinage-24 & 61 vetted bilingual clips (28~ZH, 13~EN pos.) & 24 late-2024--2026 coinages/compounds, 41 pos., 20 neg. & Title-free catalog (200--10k) or oracle prompts & Confound-free test of genuine unseen coinages \\
\addlinespace[3pt]
Chinese archive & 433 clips with episode metadata & 151 brand opportunities, 274 catalog mentions & Titles, show notes, or static 175-name retrieval & Stress test under weak title coverage \\
\addlinespace[3pt]
Synthetic & 64 constructed strings, 4 voices, 2 frames & 512 utterances grouped into 32 word pairs & Controlled 8-name lists and separate training split & Causal isolation of incumbent vs.\ entrant competition \\
\addlinespace[3pt]
Project names & 105 public and 116 archive clips & 3 names for one project (\term{OpenClaw} family) & Fixed lists and single-slot matched replacement & Real-speech competitor swap at fixed list length \\
\addlinespace[3pt]
L2-ARCTIC & 3,599 annotated recordings (24 readers) & 1,706 rare words at 72 script positions & Two 8-word lists held fixed across readers & Prompt gains stratified by phonetic deviation \\
\addlinespace[3pt]
Product case & 64 review/event clips plus 15 controls & 42 \term{iPhone Duo}, 15 \term{iPhone 12}, 22 neg. & Title, catalog, competing lists, or LoRA adapter & External prompting vs.\ lightweight parameter updates \\
\addlinespace[3pt]
LibriSpeech & All 5,559 utterances in both test splits & 1,842 recurring rare-word opportunities & Earlier segments of the same chapter only & Reference vs.\ self-predicted streaming history \\
\bottomrule
\end{tabular*}
\caption{\textbf{Overview of the nine evaluation collections.} Each collection retains its own unit of analysis and denominator. Horizon~49 supports the dated calendar replay; Breadth~84, PureCoinage-24, and the Chinese archive test cross-architecture generalization and title-free retrieval; Synthetic, Project names, and L2-ARCTIC isolate competition and acoustic mechanisms; Product case and LibriSpeech contrast external lexicons against parameter updates and streaming histories.}\label{t:panels}
\end{table*}

Our evaluation spans nine collections with distinct units of analysis (\tab{t:panels}), retaining separate denominators throughout. Horizon~49 supports the dated calendar replay; Breadth~84, \textsc{PureCoinage-24}, and the Chinese archive test cross-architecture generalization and title-free retrieval; synthetic speech, project-name swaps, and L2-ARCTIC isolate competition and acoustic mechanisms; and the \term{iPhone Duo} case and LibriSpeech contrast external lexicons against parameter updates and streaming histories.

\begin{table}[t]
\centering\tablefont
\begin{tabular*}{\linewidth}{@{\extracolsep{\fill}}lrrrrr@{}}
\toprule
Domain & Names & Pos. & Neg. & Base & Title\\
\midrule
AI tools &17&22&10&8&20\\
Cars &10&18&10&8&16\\
Chips &10&17&9&14&16\\
Devices &12&23&10&17&22\\
\midrule
Total &49&80&39&47&74\\
\bottomrule
\end{tabular*}
\caption{\textbf{Horizon~49 dated review panel.} Each positive clip contains its designated name once. The last two columns report Qwen3-ASR-1.7B hits before and after extracting title spans.}\label{t:data}
\end{table}

\subsection{Horizon~49 dated review panel and evidence chronology}
Horizon~49 comprises 119 short excerpts from 84 public videos across 72 accounts (\tab{t:data}), totaling 721.52 seconds of 16\,kHz mono speech (109 Mandarin, 10 English). Candidate clips were located via public metadata, screened acoustically prior to comparative decoding, and verified to have 119 distinct waveform hashes with no overlapping intra-video time spans. Eighty positives each contain one designated full product name, while 39 matched negatives discuss the same domain without naming the target. Counting secondary catalog mentions yields 86 total occurrences across the panel (five positives contain a second catalog name and one negative mentions another catalog entry). We cluster paired bootstrap estimates by the 49 target strings; related rebrandings such as \term{Clawdbot}, \term{Moltbot}, and \term{OpenClaw} are tracked both individually and at the family level.

For every string $w$, we record a dated public evidence anchor $e_w$ (an official announcement, product page, or version release; full chronology in Appendix~\ref{a:evidence}) and separately audit earlier prerelease reporting (\secref{s:early}). Nine positives precede the primary launch anchor---for instance, Xiaomi announced the name \term{YU7} months prior to commercial sale---while 19 were uploaded on the launch day, 26 within 1--29 days, and 35 at least 30 days later. Upload dates approximate when a production recognizer would encounter each recording. All 49 primary anchors postdate the October~2024 Whisper-v3-turbo checkpoint digest, and two (\term{A20 Pro} and \term{Pura X View}) postdate the July~2026 Qwen3-ASR snapshots. Full-clip diagnostic transcripts were prepared separately from the locked target-name labels, with numeric reading aliases registered prior to decoding; clips containing cut boundaries or filler ambiguities carry a local transcript uncertainty flag (80 of 119 clips) used in sensitivity checks.

\subsection{Contrasting Chinese archive}
To stress-test retrieval when video titles rarely contain target spellings, we include a 433-clip Chinese speech archive (2.89 hours across 77 source groups and eight source families) with episode titles and show notes. We evaluate 151 earliest-eligible brand opportunities across 142 clips (19 observed names, 58 source groups), alongside 274 total occurrences from a 31-name scoring inventory and 75 preselected negatives. Reference provenance combines publisher transcripts/subtitles (299 clips), ASR consensus (77), web verification (42), and unspecified sources (15). None of these clips is used for parameter updates, and the archive has zero waveform overlap with Horizon~49.

\subsection{Refresh-schedule intervention and retrieval protocol}\label{s:method}
Let $t_i$ denote the integer upload day of clip $i$ and $B$ a static background inventory of 112 technology names that remain eligible at all times. Only the 49 dated Horizon~49 entries are subject to schedule intervention. Under a fixed admission delay $d$, the available catalog is
\begin{equation}
 C_i(d)=B\cup\{ w:e_w\leq t_i-d\}.
 \label{eq:lag}
\end{equation}
Whereas a fixed seven-day delay withholds every entry for seven days, a periodic batch schedule with interval $P$ and calendar origin $r$ exposes each clip to catalog age
\begin{equation}
 d_i(P,r)=(t_i-r)\bmod P,\qquad 0\le r<P.
 \label{eq:phase}
\end{equation}
Substituting $d_i(P,r)$ into Eq.~\ref{eq:lag} under a shared deployment origin $r$, expected recall over uniformly weighted origins for binary target hits $h_i$ across the 80 positives $I_+$ is
\begin{equation}
 \bar R(P)=\frac{1}{P}\sum_{r=0}^{P-1}
 \frac{1}{|I_+|}\sum_{i\in I_+}h_i\big(C_i(d_i(P,r))\big).
 \label{eq:recall}
\end{equation}
We evaluate $P\in\{1,7,30,90\}$ days, testing both same-day admission ($e_w\le t_i$) and strict next-day admission ($e_w<t_i$).

\lead{Two-pass phonetic retrieval and title spans}
Every clip is first decoded independently with a language tag and no prompt across Whisper-v3-turbo~\citep{radford2023} and Qwen3-ASR-0.6B/1.7B~\citep{qwen2026}. In the title-free intervention, retrieval operates strictly on the first-pass hypothesis and the currently eligible catalog $C_i$. After normalizing numeric forms, we extract contiguous windows $u$ of up to ten units (alphabetic runs, digit runs, or Han characters; 2--24 characters total) and let $s(u,w)$ be normalized Levenshtein similarity. For the phonetic ranker, $p(\cdot)$ maps Han text to pinyin and Latin runs to Metaphone while preserving digits, scoring
\begin{align}
 a(u,w)&=0.72s(p(u),p(w))+0.28s(u,w),\nonumber\\
 S(w)&=\max_u\max\{s(u,w),a(u,w)\},
 \label{eq:phone}
\end{align}
with the phonetic term disabled for codes shorter than three characters. We evaluate two inference budgets: a \emph{fixed-three} policy that re-decodes every clip with its top three candidates (357 candidate slots across 119 clips), and a \emph{selective} policy that discards candidates below 0.68 and retries only when a surviving candidate is absent from the first pass. To isolate ranker quality from trigger rate, a matched comparison replaces phonetic candidates with the top-$k$ spelling matches on the exact same triggered clips. As a one-pass metadata comparator, we also extract up to five Latin or alphanumeric spans directly from raw video titles (contrasted against within-domain cyclic title rotation and canonical catalog lookup).

\subsection{Scoring metrics and cluster inference}
Target recall requires a complete occurrence respecting Latin alphanumeric boundaries; exact spelling additionally preserves registered casing and separators under NFKC normalization. For catalog entries $w$ with reference and predicted counts $n_{iw}$ and $\hat n_{iw}$, catalog keyword error rate is
\begin{equation}
 \mathrm{KER}_{C}=\frac{\sum_{i,w}|n_{iw}-\hat n_{iw}|}{\sum_{i,w}n_{iw}},
 \label{eq:ker}
\end{equation}
which penalizes misses, spurious repetitions, and false insertions across the entire catalog even for unprompted entries. Mixed error rate (MER) counts Han characters and Latin/digit runs; English WER uses the same tokenizer on review clips (Appendix~\ref{a:reading} specifies the LibriSpeech convention). Paired 95\% confidence intervals are computed via 10,000 cluster bootstrap resamples over target names (averaging calendar origins per clip first), with robustness checks clustering by producer, source group, and source family.

\section{Unaided baselines and refresh cadence on Horizon~49}\label{s:before}
\subsection{Recognition before an update}
\begin{table}[t]
\centering\tablefont
\begin{tabular*}{\linewidth}{@{\extracolsep{\fill}}llrrr@{}}
\toprule
System & Input & First /49 & All /80 & Exact /80\\
\midrule
Turbo & Audio &24&37&23\\
0.6B & Audio &27&38&10\\
1.7B & Audio &30&47&18\\
\midrule
Turbo & + title spans &37&62&43\\
0.6B & + title spans &48&77&33\\
1.7B & + title spans &44&74&42\\
\bottomrule
\end{tabular*}
\caption{\textbf{One opportunity per name versus all clips.} First keeps the earliest sampled positive for each name. Exact requires canonical spelling on all positives.}\label{t:first}
\end{table}

\lead{The first sampled encounter}
We sort positives by upload date, video identifier and start time. Each clip is decoded without conversation state. An opportunity need not be the first use in an entire video. On one encounter per name, audio-only recognition ranges from 24/49 to 30/49 (\tab{t:first}). On all 80 positives, the 1.7B model recognizes 47 under permissive scoring but writes only 18 exactly as registered. Both Qwen models recognize \term{A20 Pro} and miss \term{Pura X View}, the two post-snapshot anchors. A \href{https://www.macrumors.com/2025/05/06/iphone-18-pro-seven-rumored-features/}{May 2025 report} already names the former.

\questionhead{How much does a title reveal?}
Titles contain the designated name on 76/80 positives and 37/39 negatives. Automatic extraction passes it on 72 positives and 35 negatives. Four clips provide no candidate. On the 1.7B model, title spans recover 27 targets without losing a hit. The gain is 33.75 percentage points (95\% interval 21.84 to 45.59). Rotating titles within domain returns the hit count to 47, confirming that the gain comes from the specific title rather than generic domain context, and no model inserts the designated name on any of the 39 negative controls under true titles.

\begin{figure*}[t]
\centering
\includegraphics[width=\textwidth]{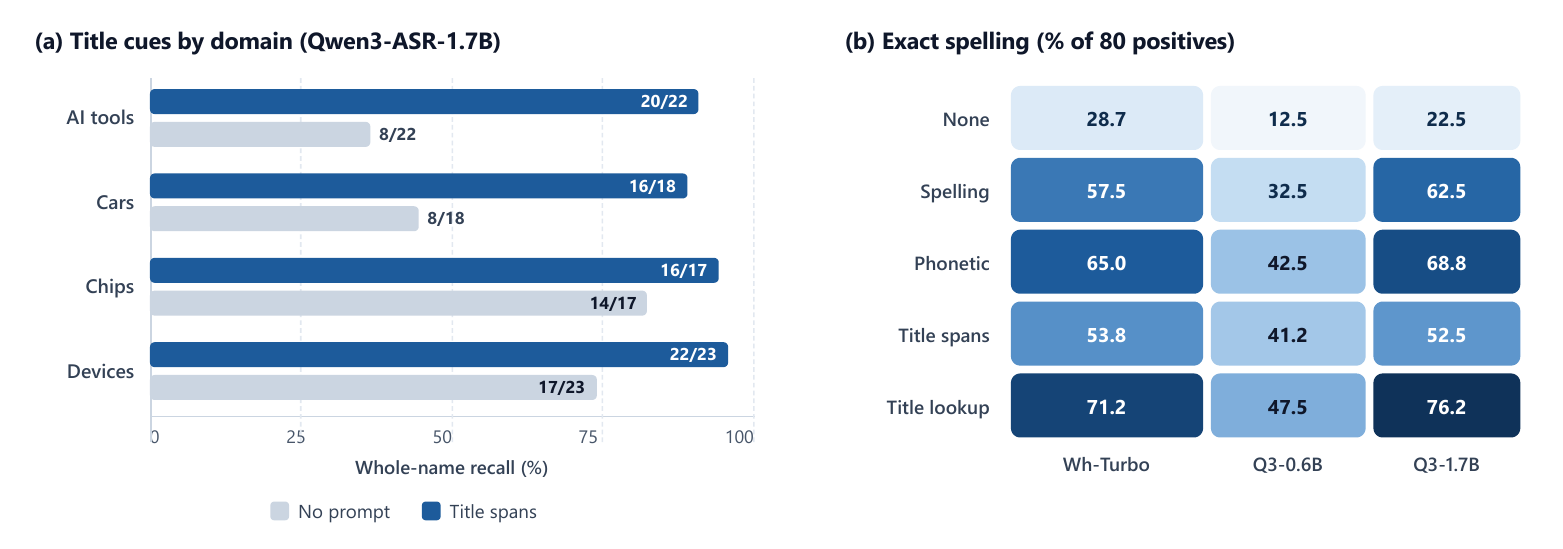}
\caption{\textbf{A title can recover a name without resolving its spelling.} (a) Whole-name hits for Qwen3-ASR-1.7B by domain. Selected reviews often advertise the answer in their titles. (b) Percent of the same 80 positives with exact spelling. Spelling and phonetic rows use selective retrieval without a title. Title lookup supplies the canonical string for matching catalog entries.}\label{f:title}
\end{figure*}

\begin{table}[t]
\small\centering
\begin{tabular*}{\linewidth}{@{\extracolsep{\fill}}llrrrr@{}}
\toprule
Model & Title & KER & Written & MER & WER\\
\midrule
Turbo & No &52.33&52.33&18.78&10.82\\
 & Yes &22.09&22.09&18.85&11.86\\
0.6B & No &51.16&81.40&14.29&14.43\\
 & Yes &\best{3.49}&51.16&11.43&12.37\\
1.7B & No &40.70&63.95&11.91&8.76\\
 & Yes &6.98&\best{17.44}&\best{8.81}&\best{8.25}\\
\bottomrule
\end{tabular*}
\caption{\textbf{Definitions of correctness.} Percent error on the review panel. KER counts 86 occurrences. Written KER excludes numeric aliases but still folds case and separators. MER and WER use 109 Chinese and ten English clips.}\label{t:quality}
\end{table}

\lead{Recovering a name and writing it correctly}
The 0.6B model often renders model numbers in Chinese characters. Of its 77 title-assisted hits, 40 survive removal of numeric aliases and 33 match exactly. For 1.7B those counts are 74, 66 and 42. This reverses their ranking by catalog error (\tab{t:quality}). The English reference has 194 units. Its WER serves to expose regressions.

In a post hoc diagnostic we look up catalog strings in the title and canonicalize only registered forms of a prompted entry actually present in the decoded text. Exact hits rise from 38 to 76 for 0.6B and from 61 to 72 for 1.7B. This requires a spelling inventory. It cannot recover \term{Pura X View} when a model writes \term{Pure X View}, as 1.7B did even with the correct title cue. The sources of context in \fig{f:title} address different failure modes.

\subsection{Refresh schedules at equal candidate count}\label{s:time}
\begin{figure*}[t]
\centering
\includegraphics[width=\textwidth]{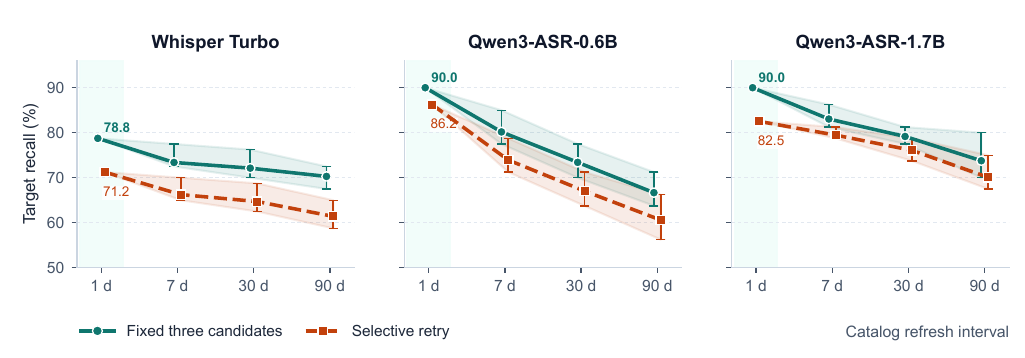}
\caption{\textbf{Recall by refresh interval, without titles.} Markers average all calendar origins at that interval. Whiskers show the worst and best origin under a shared schedule. Solid lines give every clip three candidates. Dashed lines apply the score threshold and skip resolved cases. All points use the same 80 positives.}\label{f:calendar}
\end{figure*}

\begin{table*}[t]
\centering\tablefont
\begin{tabular*}{\linewidth}{@{\extracolsep{\fill}}lrrrrcrrr@{}}
\toprule
&\multicolumn{4}{c}{Recall by interval (days)}&\multicolumn{2}{c}{Daily vs.\ 30 days (pp)}&\multicolumn{2}{c}{Catalog KER (\%)}\\
\cmidrule(lr){2-5}\cmidrule(lr){6-7}\cmidrule(l){8-9}
Model &90&30&7&1&Same day eligible&Next day&30 days&1 day\\
\midrule
Whisper-v3-turbo &70.3&72.1&73.4&78.8&$+6.63\ [0.31,14.19]$&$+0.63$&27.87&23.26\\
Qwen3-ASR-0.6B &66.7&73.4&80.2&90.0&$+16.58\ [8.18,26.27]$&$+11.08$&26.71&10.47\\
Qwen3-ASR-1.7B &73.8&79.2&83.0&90.0&$+10.83\ [4.35,18.23]$&$+6.29$&21.40&10.47\\
\bottomrule
\end{tabular*}
\caption{\textbf{Schedule effects at fixed retry count.} All 119 Horizon~49 clips are re-decoded with three entries each. Recall is a percentage of 80 positives, averaged over calendar origins. Brackets give 95\% paired name-cluster intervals in percentage points. Next-day eligibility forbids admitting a name on its evidence date; KER uses same-day eligibility.}\label{t:calendar}
\end{table*}
With three slots per recording, 1.7B recall rises from 79.17\% under a 30-day interval to 90.00\% with daily refresh (\fig{f:calendar}). The difference is 10.83 points, with similar intervals when resampling names [4.35, 18.23] or publishing accounts [4.68, 17.98]. The 30-day schedule yields 62--65 hits depending on its origin, compared with 72 under daily refresh. On the earliest clip per name, the advantage remains 9.46 points [2.11, 17.76].

Both Qwen sizes reach 72/80 with daily refresh (\tab{t:calendar}). Exact hits differ sharply, 34 on 0.6B and 63 on 1.7B. Each incurs nine catalog errors, comprising nine misses for 0.6B versus eight misses and one extra for 1.7B. Identical recall and KER can conceal substantially different outputs.

\begin{figure}[t]
\centering
\includegraphics[width=\linewidth]{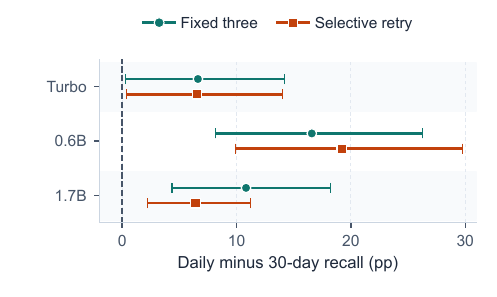}
\caption{\textbf{Two retry policies.} Daily advantage over a 30-day interval with 95\% paired intervals clustered by name. Selective retries reduce repeated audio and can change the estimated gain.}\label{f:contrasts}
\end{figure}

\questionhead{Do whole transcripts improve?}
Under the same three-candidate schedules the 1.7B model reduces Chinese MER from 9.33\% to 8.20\% over 3,157 reference units. The paired daily change is $-1.13$ points [$-2.04$, $-0.43$] over 48 name clusters. For 0.6B it is $-0.55$ [$-0.97$, $-0.19$]. Turbo improves catalog KER but its Chinese MER change is $+0.43$ [$-0.45$, 1.59]. The English 1.7B WER changes from 8.21\% to 7.73\%, less than one edit on average over schedule offsets. Ten clips from six name clusters provide little resolution here.

\subsection{Where does the gain occur?}
The contrast concentrates on young names (\tab{t:age}). A 30-day schedule admits a name by age 29 under the inclusive rule. Older clips can still receive different distractors, but all three shorter schedules reproduce 33/35 targets on 1.7B in the oldest group. The overall effect depends on this panel's high share of recently named products.

Of 80 positives, 42 have higher target coverage in the daily prompt than in the 30-day prompt, averaged over origins. Their expected hits rise from 29.33 to 38. The other 38 clips yield 34 hits under both policies. A changed prompt can also introduce new distractors.

\begin{figure*}[t]
\centering
\includegraphics[width=\textwidth]{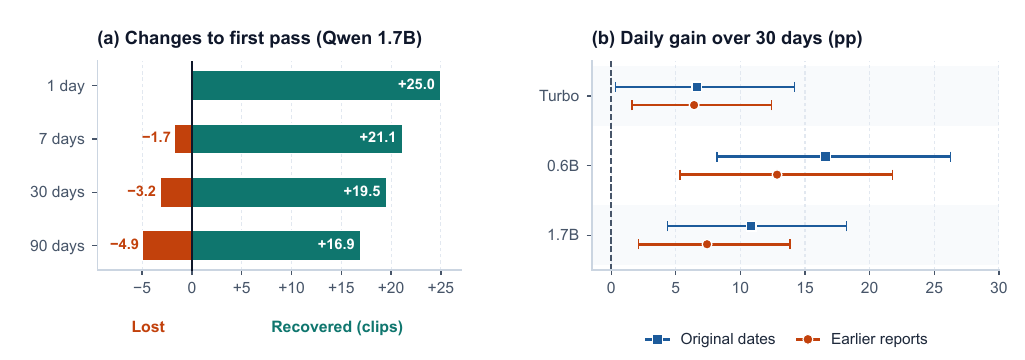}
\caption{\textbf{Why the estimate changes.} (a) Corrections and regressions per 80 positive clips for Qwen 1.7B with three candidates, averaged over calendar origins. (b) Daily advantage over 30-day refresh with the original date anchors and after advancing 31 dates. Whiskers are 95\% paired name-cluster intervals.}\label{f:audit}
\end{figure*}
Separating corrections from regressions reveals a second effect. With a 30-day schedule the model recovers 19.53 of its 33 baseline misses but damages 3.20 of its 47 correct first passes on average. Daily refresh recovers 25 misses and preserves all 47 hits. Thus 3.20 of the 8.67 expected additional hits come from avoiding new errors.

\begin{table}[t]
\centering\tablefont
\begin{tabular*}{\linewidth}{@{\extracolsep{\fill}}lrrrrr@{}}
\toprule
Age & $n$ & 30 d & 7 d & 1 d & 1 vs.\ 30\\
\midrule
Day zero &19&12.13&12.57&16&$+20.35$\\
Days 1--29 &26&18.20&20.86&23&$+18.46$\\
Day 30 or later &35&33.00&33.00&33&0.00\\
\midrule
All &80&63.33&66.43&72&$+10.83$\\
\bottomrule
\end{tabular*}
\caption{\textbf{Age at upload.} Qwen 1.7B, fixed three. Hits are means over calendar origins. The final column gives recall differences in percentage points.}\label{t:age}
\end{table}

\subsection{Same-day evidence and cadence}
Same-day uploads may precede the evidence within the day. Dropping those 19 clips reduces the 1.7B daily advantage over 30 days to 7.87 points [1.81, 14.68]. Weekly refresh retains a 4.36-point advantage over 30 days [0.72, 9.28]. Across the 210 possible common start offsets of 7- and 30-day schedules, weekly wins 195 times and ties 15 times on this subset. These are deterministic scenarios.

On these 61 clips the daily advantage over weekly is only 3.51 points [0.00, 7.94], driven by three clips. As a second check, we keep all clips but require documentation strictly before the last refresh. The 1.7B daily advantage over 30 days is then 6.29 points [1.51, 11.57]. The corresponding 0.6B estimate is 11.08 [5.56, 17.49], while Whisper drops to 0.63 [$-2.87$, 4.19]. The evidence for immediate updates is sensitive to both model and timestamp resolution.

\subsection{Would earlier reporting change the result?}\label{s:early}
A second source audit (\fig{f:audit}) searched for dated spellings of the same products, including speculative coverage. We moved 31 of the 49 entries earlier and reran the three-candidate comparison. Five revised anchors precede the October 2024 Whisper digest. Only \term{Pura X View} remains later than the July 2026 Qwen snapshots. A \href{https://www.androidauthority.com/galaxy-z-trifold-name-reveal-3578444/}{July 2025 report} already used \term{Galaxy Z TriFold}, placing that December~2025 review clip 145 days after recorded evidence so the name becomes available at all tested intervals.

For 1.7B the 30-day score rises from 63.33 to 66.07 expected hits. Daily refresh still gives 72, for an advantage of 7.42 points [2.14, 13.83]. The daily advantage over weekly falls to 3.39 points [0.00, 7.78]. The analogous daily versus 30-day estimates are 12.83 points on 0.6B and 6.42 on Whisper. This comparison assumes that early reports ultimately prove correct. Acting on rumors can also add false candidates, a cost this retrospective design does not estimate.

\subsection{Do selective retries explain the effect?}
On 1.7B the selective policy retries 81 clips per daily deployment, compared with 67.77 on average at 30 days. Its daily gain is 6.42 points [2.21, 11.20] (\fig{f:contrasts}). Fixing three slots increases this contrast even though the arms process identical audio. Retry count alone cannot explain the effect. Subword length can still differ. Appendix~\ref{a:budget} analyzes token budgets and a distinct fixed-delay experiment.

\subsection{Withholding the designated spelling}
To check the role of the target itself, we repeat the daily three-candidate run after deleting the designated entry from the available catalog. If the entry was retrieved, the fourth-ranked candidate takes the open slot. This is a label-aware diagnostic that cannot be used at inference time. The full and withheld conditions always have three candidates.

\begin{table}[t]
\centering\tablefont
\begin{tabular*}{\linewidth}{@{\extracolsep{\fill}}lrrrr@{}}
\toprule
 & Without & Full & Gain (pp) & Wins/losses\\
\midrule
Turbo &44/80&63/80&23.75&21/2\\
0.6B &40/80&72/80&40.00&32/0\\
1.7B &45/80&72/80&33.75&27/0\\
\bottomrule
\end{tabular*}
\caption{\textbf{Removing one name.} The final column shows how many positive clips gain or lose a hit when the full catalog is restored.}\label{t:ablate}
\end{table}

Restoring the designated name adds 27 hits for 1.7B (\tab{t:ablate}). All 11 clips with a daily hit and at least one 30-day miss fail under deletion. Yet the target's presence alone is insufficient. Among the $80\times30$ clip--origin pairs, 260 favor daily refresh. The target newly enters the prompt in 238 of them. The remaining 22 all involve one \term{Clawdbot} clip. Both prompts begin with \term{Clawdbot, Claude Code}. The last candidate changes from \term{Claude} to \term{Moltbot}, and the transcription recovers the target. This single contrast illustrates sensitivity to neighboring entries and decoding conditions. It cannot establish a semantic mechanism.

\subsection{How many independent gains?}
The unit of resampling matters when several products share a manufacturer or several videos come from one account. As a post hoc check we join two observations whenever they have the same catalog family or publishing account, taking the transitive closure before subsetting. The 49 names form 34 families and the 80 positives fall in 26 connected components. The largest contains 18 clips. We resample components 20,000 times, retaining all clips from each sampled component (\tab{t:joint}).

\begin{table}[t]
\centering\tablefont
\begin{tabular*}{\linewidth}{@{\extracolsep{\fill}}lrrr@{}}
\toprule
Subset & $n$ & Daily vs.\ 30 days & Daily vs.\ weekly \\
\midrule
All &80&10.83 [3.93, 19.19]&6.96 [1.88, 14.29]\\
Later &61&7.87 [1.60, 15.19]&3.51 [0.00, 9.43]\\
Filtered &23&7.39 [0.00, 17.50]&3.11 [0.00, 11.90]\\
\bottomrule
\end{tabular*}
\caption{\textbf{Dependence across products and sources.} Gains in points for 1.7B and three candidates. Later excludes same-day uploads. Filtered also excludes clips flagged for transcript uncertainty. The three rows retain 26, 23 and 13 components.}\label{t:joint}
\end{table}

Omitting one family at a time while leaving all candidate lists unchanged puts the full-sample daily advantage over a 30-day cycle between 8.68 and 11.62 points. The daily versus weekly result is more fragile. After both exclusions, every incremental hit comes from one \term{Moltbot} clip. Removing its family leaves no difference. An uncertainty flag may concern a filler word rather than the name itself. This filter changes the sampled products and their timing as well as reference quality.

\section{Cross-architecture generalization, title-free retrieval, and PureCoinage-24}\label{s:breadth}
\subsection{Breadth~84: metric sensitivity, numeral rendering, and title access}\label{s:breadth_sub}
\begin{figure*}[t]
\centering
\includegraphics[width=\linewidth]{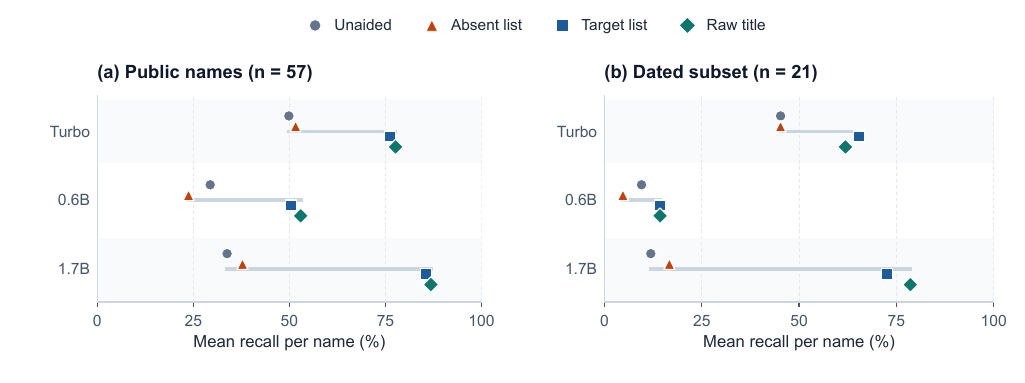}
\caption{\textbf{Breadth across product families.} Each marker weights names equally, averaging clips and list orders within name. The target list supplies the answer in one of eight slots. The absent list substitutes a distractor. Raw titles require no label lookup. The 21-name subset is entirely Mandarin and contains many version numbers.}\label{f:breadth}
\end{figure*}

While Horizon~49 isolates calendar refresh over dated launches, a complementary question asks how broadly unaided failure generalizes across product domains, metrics, and independent model families. We therefore evaluate a 159-clip breadth extension (\textbf{Breadth~84}) covering 84 distinct strings across 52 coarse product families (\fig{f:breadth}).

\lead{Additional spellings}
None of these 84 strings repeats a canonical entry from Horizon~49 or \term{iPhone Duo}. The sample includes vehicle models, games, cameras, chip names, AI systems, applications, and robotics, grouping closely related names into families (often by manufacturer). A full product string and a shorter spoken label can refer to the same product. We keep this extension separate from both Horizon~49 and the single-project test that follows.

We use 94 public clips, split into 79 positives and 15 targeted controls. An additional 65 Chinese podcast clips include 52 positives and 13 controls. Archive selection uses a prior recognizer to locate candidate segments. We report this subset separately because recoverable forms may be easier to find. The public sources were chosen by metadata and listening, without screening on these models' outputs. The first observation is the earliest sampled positive by publication date, then source, offset and clip ID. This is a property of our sample.

\begin{table}[t]
\centering\tablefont
\begin{tabular*}{\linewidth}{@{\extracolsep{\fill}}llrrr@{}}
\toprule
Scope & Model & Exact & Folded & Alias\\
\midrule
All 84 & Turbo &25&44&46\\
&0.6B &17&29&44\\
&1.7B &21&34&48\\
\midrule
Public 57 & Turbo &14&27&29\\
&0.6B &11&15&28\\
&1.7B &11&17&31\\
\midrule
Dated 21 & Turbo &5&9&10\\
&0.6B &2&2&11\\
&1.7B &1&2&12\\
\bottomrule
\end{tabular*}
\caption{\textbf{First observed hit counts without a prompt.} Each row uses one observation per name in the indicated scope. Folded matching tolerates case and selected separators. Aliases additionally allow specified alternate forms. The subsets overlap.}\label{t:breadth}
\end{table}

\lead{The metric changes the ranking}
Our primary score requires the contiguous registered name up to case and selected separators, retaining the digits of version numbers. This is stricter than the numeric rule in the calendar experiment. Exact matching preserves formatting. The alias check also permits specified local brand names and spoken numbers. On the first observation of each of 84 names, Turbo has more folded hits than either Qwen model. Allowing aliases places 1.7B two hits ahead of Turbo (\tab{t:breadth}). This sensitivity is large enough to change the apparent system preference.

\lead{The role of numbers}
On the 29 public names without digits, all three models get 15 first observations right under folded scoring. On the 28 with digits, Turbo gets 12, the 1.7B model gets two and the 0.6B model gets none. Of these 28, 26 are spoken in Mandarin. The apparent ranking may reflect how a model renders numbers.

We therefore try a simple output transformation after seeing the errors. It converts Mandarin digit sequences, decimals and unambiguous tens, hundreds and thousands to Arabic numerals. It leaves ambiguous shortened forms unchanged and uses no name list. We apply it to all Mandarin outputs in the unaided and raw-title arms. We retain Latin letters, spacing and other characters.

\begin{table}[t]
\centering\tablefont
\begin{tabular*}{\linewidth}{@{\extracolsep{\fill}}lrrrr@{}}
\toprule
&\multicolumn{2}{c}{Unaided}&\multicolumn{2}{c}{Raw title}\\
\cmidrule(lr){2-3}\cmidrule(l){4-5}
Model & Before & After & Before & After\\
\midrule
Turbo &12&11&20&20\\
0.6B &0&10&2&20\\
1.7B &2&12&22&23\\
\bottomrule
\end{tabular*}
\caption{\textbf{First hits on 28 public names with digits.} The transformation changes only number rendering, with the same recognizer outputs and scoring rule. The registered aliases in \tab{t:breadth} are a separate evaluation.}\label{t:digits}
\end{table}

The two Qwen models each gain ten unaided hits (\tab{t:digits}). The 0.6B model gains 18 title-assisted hits, closing much of the apparent gap to 1.7B. No assigned control changes its hit status. Turbo loses one correct hit when the first character in the following Mandarin phrase is converted to the digit 1 and attached to \term{Max}. A blanket conversion can corrupt boundaries. Its effects on the rest of the transcript are unmeasured.

\questionhead{How recent are these names?}
We checked earlier evidence for 19 software and AI names and 14 consumer and game names. We use February~1, 2026 as a calendar screen. Six consumer names and six software labels have earlier mentions, including four unrelated uses of the same spelling. For example, the manufacturer \href{https://www.honor.com/global/news/honor-magic8-china-launch/}{previewed Robot Phone} months before its \href{https://www.honor.com/cn/news/honor-robot-phone-launch/}{launch}. The remaining 21 names have later evidence and unresolved earlier histories. February predates the July checkpoint digests. An August screen leaves just eight names (\tab{t:eight}).

For these 21 labels the 1.7B model writes two folded names unaided. It gets 12 with the alias rule. Providing the raw title yields 17 folded hits and 20 with aliases. Turbo goes from 9 to 14 folded hits. The 0.6B model goes from 2 to 3 yet reaches 20 with aliases. A model that preserves a locally spoken number may still fail a literal search. Because these 21 post-February~2026 names span 26 Mandarin clips across 17 families and contain numerous version numerals, we next disentangle numeral formatting from architectural differences across eight frozen models.

\subsection{Lists and source titles}
\begin{table*}[t]
\centering\tablefont
\begin{tabular*}{\linewidth}{@{\extracolsep{\fill}}llrrrrrrrr@{}}
\toprule
Panel & Model & Clips & Names & None & Absent & Target & Shuffled & Title & Family gain [95\% interval]\\
\midrule
Public & Turbo &79&57&49.9&51.6&76.1&48.1&77.6&$+25.7\ [12.6,39.2]$\\
&0.6B&79&57&29.4&23.8&50.4&22.8&52.9&$+23.7\ [12.3,36.4]$\\
&1.7B&79&57&33.8&37.8&85.5&38.7&86.8&$+53.7\ [39.1,68.4]$\\
\midrule
All & Turbo &131&84&53.1&56.1&78.4&\na&\na&\na\\
&0.6B&131&84&36.0&29.8&60.1&\na&\na&\na\\
&1.7B&131&84&45.9&48.8&88.0&\na&\na&\na\\
\bottomrule
\end{tabular*}
\caption{\textbf{Mean folded recall per name (\%).} We first average over orders and recordings within name. The last column instead gives each of 41 public families equal weight and compares the raw title with unaided decoding in percentage points. Title conditions omit the private archive. Each list pair differs in one slot.}\label{t:broadlists}
\end{table*}

\lead{What an external list could supply}
For every target we create two fixed eight-entry lists differing only in one slot. One contains the target, the other a different spelling. We average forward and reverse results on the same audio, then weight names equally. Matching controls receive the same lists. This intervention uses the assigned name even when absent. It measures sensitivity to a correct lookup under favorable conditions. The other seven entries exclude the target's family.

On 57 public names the 1.7B model improves from 37.8\% to 85.5\% when the target replaces a distractor (\tab{t:broadlists}). The equal-family change is 45.7\pp{} (32.9 to 58.6). Reversing the informed list changes eight of 79 positive decisions. On the 29 archive names it moves from 68.1\% to 93.1\%. Two of those names also occur in public recordings. Their scores are combined by name only in the 84-name analysis.

\lead{What the title actually supplies}
For every public clip we pass the source title to the recognizer. The control rotates titles over other sources within language. One rotated title happens to include the target \term{Fable}. For 1.7B, source titles raise mean recall from 33.8\% to 86.8\%, compared with 38.7\% after rotation. Thirty-nine positive clips gain a match and one loses it relative to unaided recognition. Turbo and 0.6B each insert the target on one of 15 negative clips. The 1.7B model has none on this small set.

\begin{figure*}[t]
\centering
\includegraphics[width=\linewidth]{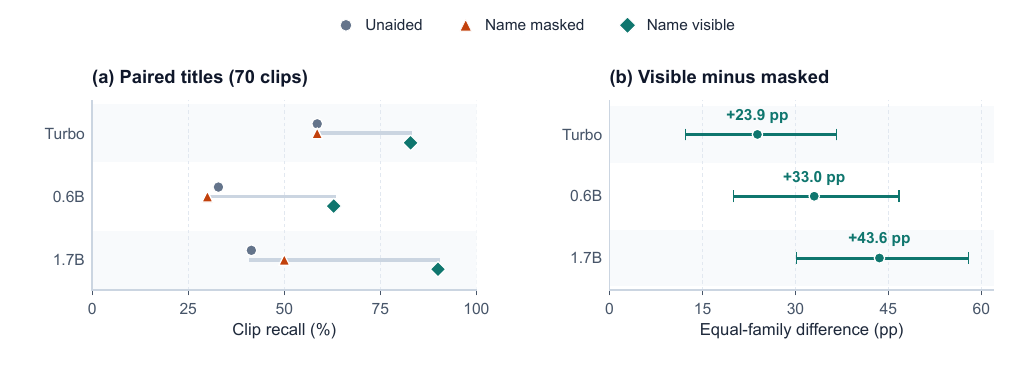}
\caption{\textbf{Does the title still help without the name?} For 70 positives the raw title includes the registered form. (a) We compare the same compatibility-normalized title with and without this span. (b) We average within each of 51 names and then within 38 families. Intervals resample whole families.}\label{f:visible}
\end{figure*}

\questionhead{Is the surrounding topic enough?}
Titles directly contain the target in 70 of 79 positives and 13 of 15 controls. In an additional paired test we normalize a title once, then either retain it or replace each matching span with an ellipsis. Both arms use the same examples and batch construction rule. On these 70 positives, 1.7B has 29 hits with no cue, 35 after masking and 63 with the name visible (\fig{f:visible}). All 28 changed decisions between the two title conditions favor the visible spelling. Turbo has 41, 41 and 58 hits. The 0.6B model has 23, 21 and 44. Removing the string also changes syntax, length and tokenization.

Only nine positive titles lack a canonical match. Some retain an alias, translation or part of the name. On those clips the raw title gives 1.7B five hits against three unaided. Title-rich samples measure a useful route to external spellings but leave performance on ordinary conversation poorly determined.

\questionhead{Can a hit come from copying?}
Yes. For \term{Opus 4.7}, one ordered list causes 1.7B to print all eight entries. Under reversal the name appears in a sentence. Rejecting full list echoes lowers the public informed score from 85.5\% to 84.6\%. Three outputs contain the entire source title after folding. Counting them as misses reduces raw-title recall to 83.8\%. This is conservative because a speaker may read a title verbatim. A target hit alone cannot certify the surrounding transcript.

\subsection{Eight models across five architectures and four eras}\label{s:crossarch}
Two core questions follow from the three-model Breadth~84 study: \emph{first}, whether the emerging-name bottleneck persists across independent ASR architectures and earlier checkpoint eras; and \emph{second}, how much external-lexicon gain survives when video titles are removed entirely.

\begin{figure*}[t]
\centering
\includegraphics[width=\textwidth]{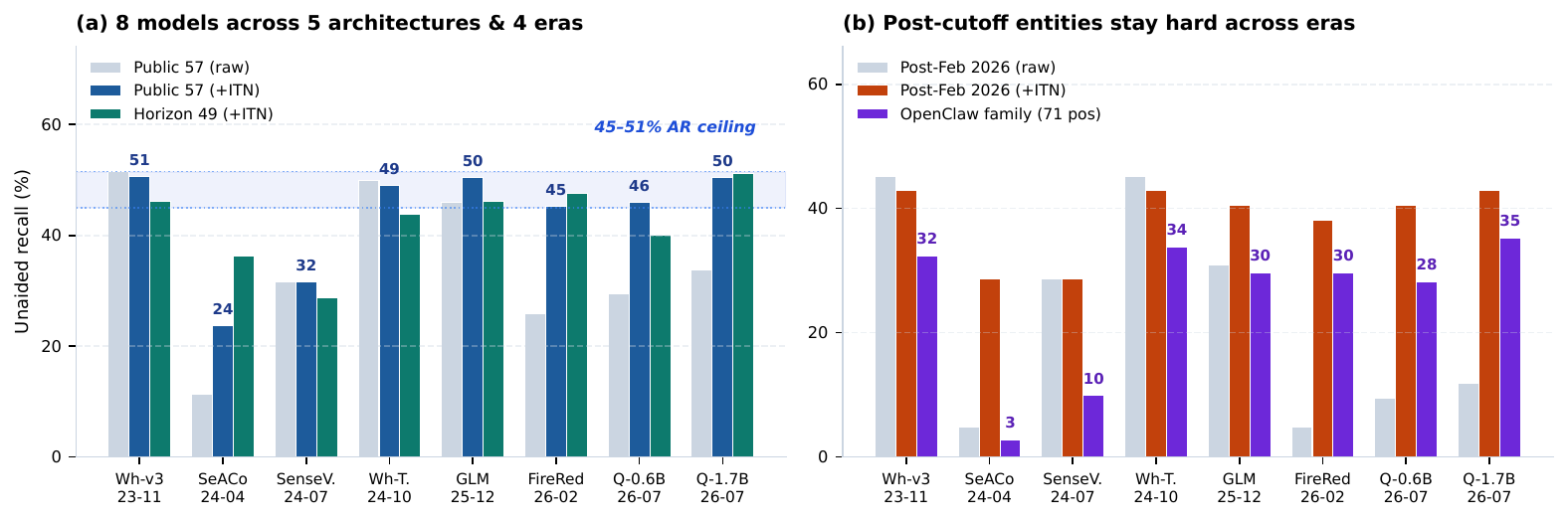}
\caption{\textbf{Cross-architecture and multi-era unaided generalization.} (a)~Eight frozen ASR models spanning five architectures and four release eras (2023--2026) evaluated on Public~57 (79 positives) and Horizon~49 (80 positives). After Mandarin numeral normalization (ITN), all six autoregressive models converge into a narrow 45--51\% band on Public~57, whereas both non-autoregressive models (SeACo-Paraformer and SenseVoiceSmall) trail at 23.7--31.6\%. (b)~On post-February~2026 names (21 names) and the OpenClaw/Clawdbot/Moltbot family (71 public positives), low unaided recall persists across every model era and architecture.}\label{f:crossarch}
\end{figure*}

We extend unaided evaluation to five additional frozen checkpoints spanning four distinct paradigms: \textbf{Whisper-large-v3} (Nov.~2023, 1.55B full encoder-decoder; \citealp{radford2023}), \textbf{SenseVoiceSmall} (Jul.~2024, 0.23B non-autoregressive CTC/SANM; \citealp{an2024sensevoice}), \textbf{SeACo-Paraformer} (2024, 0.22B dedicated non-autoregressive contextual biasing ASR; \citealp{shi2024seaco}), \textbf{GLM-ASR-Nano-2512} (Dec.~2025, 2.2B Audio-LLM; \citealp{glmasr2025}), and \textbf{FireRedASR2-AED} (Feb.~2026, 1.1B Conformer attention-encoder-decoder; \citealp{fireredasr2026}). Together with Whisper-v3-turbo (Oct.~2024; \citealp{radford2023}) and Qwen3-ASR-0.6B/1.7B (Jul.~2026; \citealp{qwen2026}), this yields an eight-model, five-architecture matrix across four release eras (\tab{t:crossarch}). All five 2023--2025 checkpoints strictly predate the 2026 product launches in Horizon~49, Post-Feb~2026 (21-name), OpenClaw-family, and \term{iPhone Duo} panels.

\begin{table*}[t]
\centering\tablefont
\begin{tabular*}{\linewidth}{@{\extracolsep{\fill}}lllrrrrrr@{}}
\toprule
& & & \multicolumn{2}{c}{Horizon 49 (80 pos)} & \multicolumn{2}{c}{Public 57 (\%)} & Post-Feb & OpenClaw \\
\cmidrule(lr){4-5}\cmidrule(lr){6-7}\cmidrule(lr){8-8}\cmidrule(l){9-9}
Model & Era & Architecture & Folded & +ITN & Folded & +ITN & 21 (+ITN) & 71 pos \\
\midrule
Whisper-large-v3 & 2023-11 & Enc-Dec (1.55B) & 48.8 & 46.2 & 51.6 & 50.7 & 42.9 & 32.4 \\
SeACo-Paraformer & 2024-04 & Non-AR Hotword (0.22B) & 15.0 & 36.2 & 11.4 & 23.7 & 28.6 & 2.8 \\
SenseVoiceSmall & 2024-07 & Non-AR CTC (0.23B) & 28.8 & 28.8 & 31.6 & 31.6 & 28.6 & 9.9 \\
Whisper-v3-turbo & 2024-10 & Enc-Dec (0.8B) & 46.2 & 43.8 & 49.9 & 49.0 & 42.9 & 33.8 \\
GLM-ASR-Nano-2512 & 2025-12 & Audio-LLM (2.2B) & 36.2 & 46.2 & 46.0 & 50.4 & 40.5 & 29.6 \\
FireRedASR2-AED & 2026-02 & Conformer-AED (1.1B) & 21.2 & 47.5 & 25.9 & 45.2 & 38.1 & 29.6 \\
Qwen3-ASR-0.6B & 2026-07 & Audio-LLM (0.6B) & 20.0 & 40.0 & 29.4 & 46.0 & 40.5 & 28.2 \\
Qwen3-ASR-1.7B & 2026-07 & Audio-LLM (1.7B) & 35.0 & \best{51.2} & 33.8 & \best{50.4} & \best{42.9} & \best{35.2} \\
\bottomrule
\end{tabular*}
\caption{\textbf{Cross-architecture unaided recall (\%).} All eight models are evaluated on identical audio without prompts or titles. Horizon~49 scores strict folded matching without registered aliases (vs.\ permissive alias scoring in \tab{t:first}). Applying context-free Mandarin numeral normalization (+ITN) collapses the apparent gap among all six autoregressive models into a 45--51\% ceiling on Public~57 and 40--51\% on Horizon~49, whereas both non-autoregressive models trail sharply. False positives on negative controls are 0 across all eight models.}\label{t:crossarch}
\end{table*}

\lead{Numeral rendering hides cross-architecture convergence}
Before numeral normalization, models appear sharply separated: FireRedASR2-AED (25.9\%) and Qwen3-ASR-0.6B/1.7B (29.4\%/33.8\%) trail Whisper-large-v3 (51.6\%) and GLM-ASR-Nano-2512 (46.0\%) by 15--25 percentage points on Public~57. Applying the context-free Mandarin ITN rule from \secref{s:breadth_sub} without any catalog lookup collapses this gap (\fig{f:crossarch}a): FireRedASR2-AED jumps by $+19.3$\pp{} to 45.2\% ($+26.3$\pp{} to 47.5\% on Horizon~49), Qwen3-ASR-1.7B jumps by $+16.6$\pp{} to 50.4\% (51.2\% on Horizon~49), and GLM-ASR-Nano-2512 rises to 50.4\%. Six autoregressive models spanning three distinct architectures (Whisper Enc-Dec, Conformer-AED, and two independent Audio-LLM families) converge into a tight \textbf{45.2--50.7\% unaided ceiling} on Public~57. Only non-autoregressive SenseVoiceSmall (which already applies built-in ITN) remains lower at 31.6\%. The same ITN effect appears on \term{iPhone 12} control clips: raw retention is 4/23 for GLM-ASR-Nano-2512 and 0/23 for FireRedASR2-AED, rising to 16/23 and 15/23 after converting Mandarin numerals.

\lead{Post-cutoff entities fail across every architecture}
On the 21 post-February~2026 names (\fig{f:crossarch}b), all six autoregressive models score between 38.1\% and 42.9\% after ITN, regardless of whether the checkpoint froze in 2023 (Whisper-large-v3, 42.9\%), December~2025 (GLM-ASR-Nano-2512, 40.5\%), or July~2026 (Qwen3-ASR-1.7B, 42.9\%). On the 71 public OpenClaw/Clawdbot/Moltbot positives, every autoregressive model lands in a narrow 28.2--35.2\% band while SenseVoiceSmall drops to 9.9\% (7/71). On the 22 Mandarin \term{iPhone Duo} clips, unaided hits are 0/22 for SenseVoiceSmall and FireRedASR2-AED, 4/22 for Whisper-large-v3, and 5/22 for GLM-ASR-Nano-2512. Emerging-name failure is therefore neither a formatting artifact nor an idiosyncrasy of a single model family.

\subsection{Title-free dynamic retrieval on the 84-name breadth set}
To decouple external-lexicon gains from title-rich sampling, we construct a realistic 196-entry catalog combining all 84 breadth names with the 112 static background names from \secref{s:method}, and hide all video titles. For each of the 159 breadth clips (131 positives, 28 negatives), we retrieve the top three candidates solely from the model's unaided first-pass transcript using the exact spelling and pinyin--Metaphone phonetic rankers of Eq.~\ref{eq:phone}, then re-decode with Qwen3-ASR-1.7B and 0.6B. We also evaluate a selective guarded variant that accepts a phonetic retry only when the top candidate clears the 0.68 score threshold, preserves length within $[0.6L, 1.6L+2]$ (unified with Appendix~\ref{a:methods}), and avoids copying all three candidates.

\begin{figure*}[t]
\centering
\includegraphics[width=\textwidth]{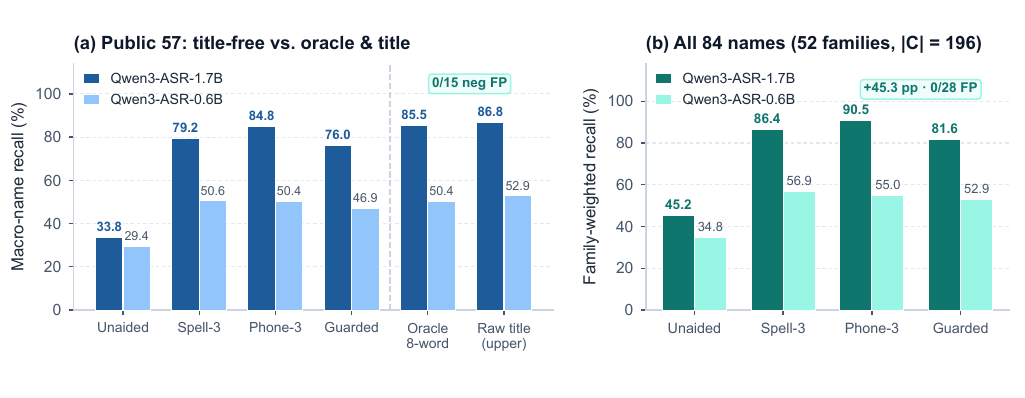}
\caption{\textbf{Title-free dynamic retrieval over a 196-name catalog.} Without access to video titles, retrieving three candidates from the first-pass transcript using pinyin--Metaphone phonetic matching raises Qwen3-ASR-1.7B macro-name recall on Public~57 from 33.8\% to 84.8\%---matching oracle eight-word lists (85.5\%) and raw titles (86.8\%) with zero false positives on negative controls. On All~84 names (including 65 title-less private podcast clips), family-weighted recall rises by $+45.3$\pp{} [33.3, 57.5] with 0/28 negative false positives.}\label{f:titlefree}
\end{figure*}

\begin{table}[t]
\centering\tablefont
\begin{tabular*}{\linewidth}{@{\extracolsep{\fill}}llrrrr@{}}
\toprule
Scope & Condition & Macro & Fam. & Micro & FP \\
\midrule
Public 57 & Unaided (1.7B) & 33.8 & 36.1 & 40.5 & 0/15 \\
(41 fam.) & Spelling top-3 & 79.2 & 85.9 & 82.3 & 0/15 \\
 & Phonetic top-3 & \best{84.8} & \best{89.8} & \best{86.1} & 0/15 \\
 & Phonetic + guard & 76.0 & 83.3 & 78.5 & 0/15 \\
\midrule
All 84 & Unaided (1.7B) & 45.9 & 45.2 & 51.9 & 0/28 \\
(52 fam.) & Spelling top-3 & 82.1 & 86.4 & 84.7 & 0/28 \\
 & Phonetic top-3 & \best{85.9} & \best{90.5} & \best{86.3} & 0/28 \\
 & Phonetic + guard & 77.8 & 81.6 & 80.2 & 0/28 \\
\midrule
All 84 & Unaided (0.6B) & 36.0 & 34.8 & 38.9 & 0/28 \\
(52 fam.) & Spelling top-3 & \best{57.7} & \best{56.9} & \best{60.3} & 0/28 \\
 & Phonetic top-3 & 57.4 & 55.0 & 60.3 & 0/28 \\
 & Phonetic + guard & 55.9 & 52.9 & 58.8 & 0/28 \\
\bottomrule
\end{tabular*}
\caption{\textbf{Title-free retrieval on the 84-name breadth extension ($|C|=196$).} All percentages are folded recall without video titles. On Qwen3-ASR-1.7B, phonetic top-3 yields a paired family-weighted gain of $+53.7$\pp{} [39.8, 67.7] on Public~57 and $+45.3$\pp{} [33.3, 57.5] on All~84 over unaided decoding.}\label{t:titlefree}
\end{table}

On Qwen3-ASR-1.7B, first-pass retrieval from the 196-name catalog achieves 91.6\% Recall@3 (120/131) with spelling and 93.1\% (122/131) with phonetic matching. Second-pass decoding turns those candidates into large, statistically robust gains (\tab{t:titlefree}, \fig{f:titlefree}): on Public~57, phonetic top-3 lifts macro-name recall from 33.8\% to 84.8\% ($+53.7$\pp{} [39.8, 67.7] family-weighted), outperforming spelling top-3 (79.2\%) by $+5.6$\pp{} and nearly matching both oracle eight-word lists (85.5\%) and raw titles (86.8\%)---entirely without titles and with \textbf{0/15 false positives} on negative controls. Across all 84 names (including 65 title-less Mandarin podcast segments), phonetic top-3 lifts 1.7B from 45.9\% to 85.9\% ($+45.3$\pp{} [33.3, 57.5] family-weighted, 0/28 negative false positives). Applying the conservative fallback guard reduces full-list copying while retaining $+47.2$\pp{} (Public~57) and $+36.4$\pp{} (All~84) gains. Crucially, even after removing numeral-formatting differences via symmetric bilingual ITN (treating Mandarin \emph{qi} and English \term{seven} as \term{7}, while folding case and spaces), Qwen3-ASR-1.7B still gains $+34.7$\pp{} on Public~57 (51.0\% to 85.7\%) and $+29.1$\pp{} on All~84 (57.4\% to 86.5\%) from title-free phonetic Top-3 retrieval. On Qwen3-ASR-0.6B, title-free retrieval still yields $+22.1$\pp{} [13.1, 32.0] on All~84, though lower prompt fidelity caps absolute recall at 57.7\%.

\lead{Entity-type stratification: coinages vs.\ serial versions}
Aggregate recall over a heterogeneous catalog mixes fundamentally different lexical phenomena: serial version increments (\term{A19 Pro}/\term{A20 Pro}, \term{Switch 2}, \term{DeepSeek V4}) require no unseen root spelling, alphanumeric model codes (\term{Xiaomi YU7}, \term{MONA L05}, \term{A7M5}) introduce Mandarin letter--digit pronunciation ambiguity, and established brands (\term{Starlink}, \term{Falcon 9}, \term{Supabase}) inflate unaided baselines. \tab{t:taxonomy} stratifies Horizon~49 and Breadth~84 into four mutually exclusive categories under symmetric bilingual ITN and space/case folding. On Horizon~49, truly opaque coinages (\term{Clawdbot}, \term{Moltbot}, \term{Lovart}, \term{Manus}, \term{Seedance}, \term{Windsurf}, \term{Xuanjie O1}) collapse across every frozen model (0.0--25.0\%), whereas serial version increments already reach 48.8--68.3\% unaided. On Breadth~84, established controls reach 73.1--76.9\% unaided (96.2\% with title-free retrieval), while opaque coinages (47.1\%) and alphanumeric/serial codes (45.0\%) show the largest recovery from title-free phonetic retrieval ($+41.1$\pp{} and $+37.8$\pp{}, respectively).

\begin{table*}[t]
\centering\tablefont
\begin{tabular*}{\linewidth}{@{\extracolsep{\fill}}llrrrrrrr@{}}
\toprule
Panel & Entity category (names / clips) & SeACo & SenseV. & Wh-T. & GLM & FR2 & Q1.7B & Q1.7B+TF \\
\midrule
Horizon 49 & \textbf{Opaque coinages} (7 / 12) & \na & 0.0 & 25.0 & 8.3 & 8.3 & 25.0 & \na \\
(clip \%) & Novel compositions (17 / 27) & \na & 33.3 & 51.9 & 48.1 & 59.3 & 63.0 & \na \\
 & Serial versions / codes (25 / 41) & \na & 41.5 & 48.8 & 68.3 & 65.9 & 58.5 & \na \\
\midrule
Breadth 84 & \textbf{Opaque coinages} (17 / 26) & 20.6 & 32.4 & 50.0 & 64.7 & \na & 47.1 & \best{88.2} \\
(macro \%) & Novel compositions (24 / 38) & 31.2 & 39.6 & 61.5 & 61.5 & \na & 71.9 & \best{84.7} \\
 & Serial versions / codes (30 / 42) & 23.9 & 22.2 & 44.4 & 45.6 & \na & 45.0 & \best{82.8} \\
 & Established controls (13 / 25) & 26.9 & 38.5 & 61.5 & 76.9 & \na & 73.1 & \best{96.2} \\
\bottomrule
\end{tabular*}
\caption{\textbf{Stratification by entity novelty under symmetric bilingual ITN and space/case folding (\%).} Treating Mandarin and English spoken numerals equivalently (e.g., Mandarin \emph{qi} and English \term{seven} mapped to \term{7}, preserving literal terms such as \term{DreamZero}) separates genuine coinage failure (0--25\% unaided on Horizon~49) from serial version increments and established controls. Q1.7B+TF denotes title-free phonetic Top-3 retrieval over the 196-entry catalog.}\label{t:taxonomy}
\end{table*}

\subsection{Catalog noise scaling and dedicated contextual biasing}
Two realistic deployment questions immediately follow: (1)~how does title-free Top-3 retrieval degrade when daily ingestion floods the catalog with thousands of real-world tech distractors and rumor names, and (2)~how does a prompt-based Audio-LLM compare against a dedicated industrial hotword ASR architecture?

\begin{figure*}[t]
\centering
\includegraphics[width=\textwidth]{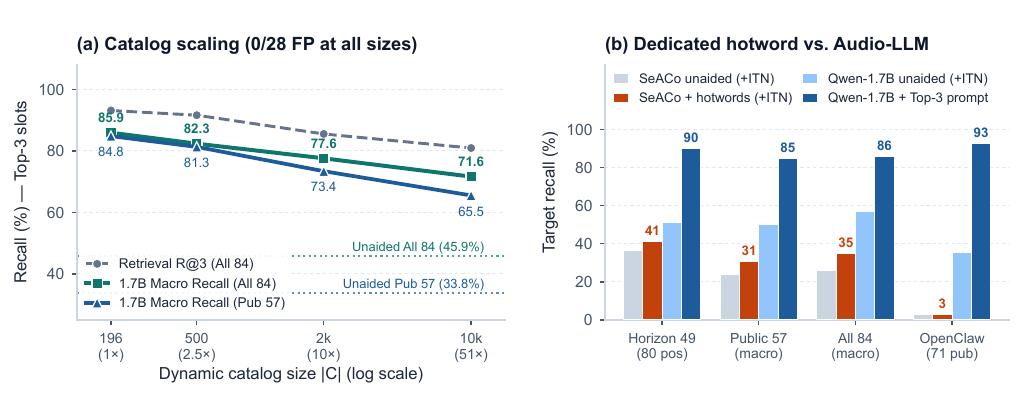}
\caption{\textbf{Catalog scaling and dedicated contextual biasing.} (a)~Scaling the title-free catalog 51$\times$ from 196 to 10,000 realistic tech/product distractors (fixed Top-3 slots) reduces Qwen3-ASR-1.7B macro recall gracefully from 85.9\% to 71.6\% on All~84 (65.5\% on Public~57), preserving $+32.9$\pp{} [21.8, 44.6] family-weighted gain with 0/28 negative false positives at every scale. (b)~Dedicated non-autoregressive \textsc{SeACo-Paraformer} vs.\ Qwen3-ASR-1.7B (+ITN): Horizon~49 compares SeACo oracle hotwords against Qwen daily 3-slot refresh; Public~57 and All~84 compare matched title-free Top-3 retrieval; OpenClaw compares 3-project-name biasing (SeACo on 71 public positives vs.\ Qwen on the 56-clip fixed-list panel of \secref{s:voices}).}\label{f:scaling}
\end{figure*}

\begin{table}[t]
\centering\tablefont
\begin{tabular*}{\linewidth}{@{\extracolsep{\fill}}rrrrrr@{}}
\toprule
$|C|$ & R@3 & Macro & Fam. & $\Delta$ Fam.\ [95\% CI] & FP \\
\midrule
196 & 93.1 & \best{85.9} & \best{90.5} & $+45.3\ [33.3,57.5]$ & 0/28 \\
500 & 91.6 & 82.3 & 86.2 & $+41.0\ [29.3,52.9]$ & 0/28 \\
2,000 & 85.5 & 77.6 & 84.2 & $+39.0\ [27.4,50.9]$ & 0/28 \\
10,000 & 80.9 & 71.6 & 78.2 & $+32.9\ [21.8,44.6]$ & 0/28 \\
\bottomrule
\end{tabular*}
\caption{\textbf{Catalog noise scaling on All~84 (Qwen3-ASR-1.7B, title-free Top-3).} Realistic tech, model, vehicle, and phonetic-neighborhood distractors are added without touching audio or retrieval hyperparameters. Negative false positives remain 0/28 across all scales.}\label{t:scaling}
\end{table}

\lead{Graceful degradation under 51$\times$ catalog inflation}
We expand the 196-entry breadth catalog to $|C|\in\{500, 2{,}000, 10{,}000\}$ by injecting deterministic, realistic tech/consumer/vehicle/AI-model distractors and phonetic-neighborhood variants (strictly disjoint from the 84 targets), while keeping all retrieval weights (0.72/0.28), Top-3 capacity, and Qwen3-ASR-1.7B decoding fixed (\tab{t:scaling}, \fig{f:scaling}a). Retrieval Recall@3 declines smoothly from 93.1\% at $|C|=196$ to 80.9\% at $|C|=10{,}000$, and All-84 macro-name recall drops from 85.9\% to 71.6\% (Public~57: 84.8\% to 65.5\%). This confirms that unbounded catalog growth imposes a real retrieval tax ($-14.3$\pp{} over a 51$\times$ expansion), reinforcing why production systems should prune stale or low-prior candidates; nonetheless, even at 10,000 entries, title-free retrieval retains $+32.9$\pp{} [21.8, 44.6] family-weighted gain on All~84 ($+38.5$\pp{} [25.1, 51.9] on Public~57) with 0/28 negative false positives.

\lead{Dedicated contextual biasing vs.\ Audio-LLM prompting}
To contrast prompt-conditioned Audio-LLMs against dedicated contextual ASR, we evaluate \textsc{SeACo-Paraformer}~\citep{shi2024seaco} under identical unaided, title-free Top-3, and oracle hotword conditions (\fig{f:scaling}b). With Mandarin ITN, \textsc{SeACo-Paraformer} improves cleanly from 25.8\% to 34.7\% (Top-3) and 36.9\% (oracle) on All~84 (Horizon~49: 36.2\% to 41.2\%), maintaining 0/28, 0/39, and 0/34 negative false positives across Breadth, Horizon, and OpenClaw. Stratifying Breadth~84 by script reveals the architectural mechanism: on pure Han-character emerging names (6 names), \textsc{SeACo-Paraformer} doubles clip recall from 33.3\% to 50.0\% (Top-3) and 66.7\% (oracle); on Latin-only coinages (73 names, 119 clips), however, its fixed 8,404-token Chinese-centric vocabulary caps recall at 35.3\% (Top-3) and 37.0\% (oracle), and OpenClaw public recall stays at 2.8\% (2/71) even with exact hotwords. Open-vocabulary BPE prompting in Audio-LLMs thus unlocks a qualitatively stronger regime for cross-lingual emerging tech entities, while inheriting higher sensitivity to prompt ordering and copying.

\subsection{PureCoinage-24: isolating genuine opaque coinages}\label{s:purecoinage}
The entity-type stratification in \tab{t:taxonomy} highlights a key methodological critique of mixed product-name benchmarks: including serial version increments (\term{A19 Pro}/\term{A20 Pro}, \term{Switch 2}), letter-by-letter acronyms on mature brands (\term{Gemini CLI}), Mandarin homophone traps, or standalone mature brands (\term{Starlink}) simultaneously inflates unaided baselines and confounds vocabulary novelty with numeral ITN. To verify that our core findings sharpen rather than weaken once every such confound is removed, we construct \textbf{\textsc{PureCoinage-24}}: 24 strictly vetted late-2024--2026 opaque coinages and non-serial novel product compounds (\term{Clawdbot}, \term{CodeBuddy}, \term{Comet}, \term{Dia}, \term{Galaxy Z TriFold}, \term{Genspark}, \term{Kling}, \term{Lovart}, \term{MacBook Neo}, \term{Manus}, \term{Mastra}, \term{Moltbot}, \term{Nano Banana}, \term{NemoClaw}, \term{OpenClaw}, \term{OpenMausBot}, \term{Pokopia}, \term{Qoder}, \term{Saros}, \term{Seedance}, \term{SellBird}, \term{Windsurf}, \term{WorkBuddy}, and \term{iPhone Duo}), paired with 41 verified positive clips (28 Mandarin, 13 English) and 20 matched negative controls (61 clips total). Fresh candidate recordings were localized to exact spoken mentions using an independent 9-second sliding-window scan with SenseVoiceSmall and audited to remove off-topic cuts (retaining only clips where the target entity is audibly spoken, without selecting on unaided recognition difficulty).

\begin{figure*}[t]
\centering
\includegraphics[width=\textwidth]{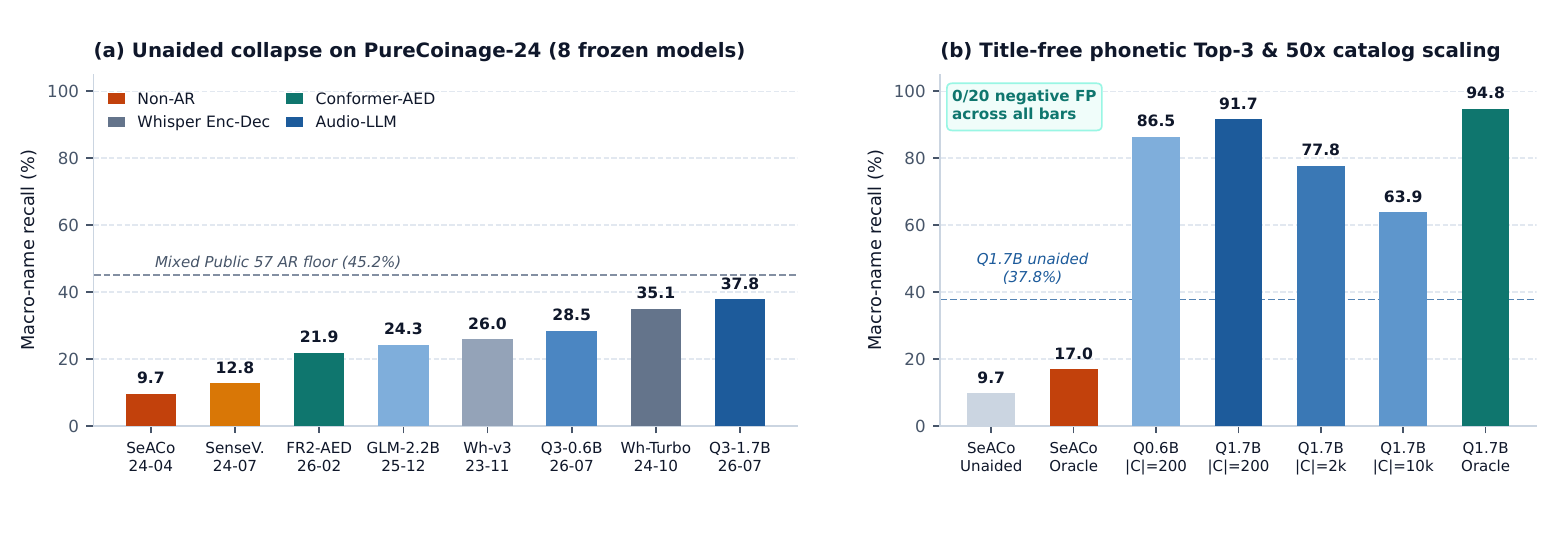}
\caption{\textbf{\textsc{PureCoinage-24} benchmark (24 genuine 2025--2026 coinages, 41 positives, 20 negatives).} (a)~Excluding serial versions, letter acronyms, Mandarin homophones, and mature brands drops unaided macro-name recall across all eight frozen models (five architectures, four eras) to 9.7--37.8\%---strictly below the 45.2\% autoregressive floor of mixed Public~57, with zero numeral-ITN lift. (b)~Title-free phonetic Top-3 retrieval lifts Qwen3-ASR-0.6B to 86.5\% and 1.7B to 91.7\% (approaching 94.8\% oracle), scales gracefully to 77.8\% ($|C|=2\text{k}$) and 63.9\% ($|C|=10\text{k}$), and outperforms \textsc{SeACo-Paraformer} (17.0\% even with oracle hotwords) by $>74$\pp{}, with 0/20 negative false positives across every condition.}\label{f:purecoinage}
\end{figure*}

\begin{table*}[t]
\centering\tablefont
\begin{tabular*}{\linewidth}{@{\extracolsep{\fill}}lllrrrr@{}}
\toprule
Model & Condition & Catalog $|C|$ & Macro (\%) & Micro (\%) & $\Delta$ Macro [95\% CI] & Neg.\ FP \\
\midrule
SeACo-Paraformer (0.22B) & Unaided & --- & 9.7 & 12.2 & --- & 0/20 \\
SenseVoiceSmall (0.23B) & Unaided & --- & 12.8 & 12.2 & --- & 0/20 \\
FireRedASR2-AED (1.1B) & Unaided & --- & 21.9 & 24.4 & --- & 0/20 \\
GLM-ASR-Nano-2512 (2.2B) & Unaided & --- & 24.3 & 26.8 & --- & 0/20 \\
Whisper-large-v3 (1.55B) & Unaided & --- & 26.0 & 34.1 & --- & 0/20 \\
Qwen3-ASR-0.6B (0.6B) & Unaided & --- & 28.5 & 29.3 & --- & 0/20 \\
Whisper-v3-turbo (0.8B) & Unaided & --- & 35.1 & 39.0 & --- & 0/20 \\
Qwen3-ASR-1.7B (1.7B) & Unaided & --- & 37.8 & 41.5 & --- & 0/20 \\
\midrule
SeACo-Paraformer (0.22B) & Title-free phonetic Top-3 & 200 & 17.0 & 22.0 & $+7.3\ [1.0, 14.6]$ & 0/20 \\
SeACo-Paraformer (0.22B) & Oracle hotwords & --- & 17.0 & 22.0 & $+7.3\ [1.0, 14.6]$ & 0/20 \\
Qwen3-ASR-0.6B (0.6B) & Title-free phonetic Top-3 & 200 & 86.5 & 87.8 & $+58.0\ [40.6, 74.7]$ & 0/20 \\
Qwen3-ASR-1.7B (1.7B) & Title-free phonetic Top-3 & 200 & \best{91.7} & \best{95.1} & $+53.8\ [35.1, 71.9]$ & 0/20 \\
Qwen3-ASR-1.7B (1.7B) & Title-free phonetic Top-3 & 2,000 & 77.8 & 82.9 & $+39.9\ [22.6, 58.0]$ & 0/20 \\
Qwen3-ASR-1.7B (1.7B) & Title-free phonetic Top-3 & 10,000 & 63.9 & 68.3 & $+26.0\ [11.8, 42.0]$ & 0/20 \\
Qwen3-ASR-1.7B (1.7B) & Oracle 1-name prompt & --- & 94.8 & 95.1 & $+56.9\ [38.5, 75.0]$ & 0/20 \\
\bottomrule
\end{tabular*}
\caption{\textbf{\textsc{PureCoinage-24} full cross-architecture and title-free retrieval results.} Folded matching over 24 strictly vetted opaque coinages (41 positives, 20 negatives); because no target contains numerals, context-free ITN adds 0.0\pp{} across all eight unaided models. Retrieval Recall@3 is 95.1\% ($|C|=200$), 90.2\% ($|C|=2{,}000$), and 82.9\% ($|C|=10{,}000$). Paired 95\% CIs use 10,000 name-cluster bootstrap resamples.}\label{t:purecoinage}
\end{table*}

Evaluating the complete eight-model matrix on \textsc{PureCoinage-24} (\tab{t:purecoinage}, \fig{f:purecoinage}) sharpens every conclusion of the study. \emph{First}, without serial numbers or established brands, every frozen architecture collapses strictly below the 45.2\% autoregressive floor of mixed Public~57: non-autoregressive models fall to 9.7--12.8\%, Conformer-AED (FireRedASR2-AED) to 21.9\%, 2.2B Audio-LLM (GLM-ASR-Nano-2512) to 24.3\%, Whisper-large-v3 to 26.0\%, Whisper-v3-turbo to 35.1\%, and Qwen3-ASR-1.7B to 37.8\%, with 0.0\pp{} lift from numeral ITN. \emph{Second}, title-free pinyin--Metaphone Top-3 retrieval ($|C|=200$, 95.1\% Recall@3) produces even larger gains than on the mixed breadth set: Qwen3-ASR-1.7B jumps by $+53.8$\pp{} [35.1, 71.9] to 91.7\% macro recall (95.1\% micro, matching the 94.8\% oracle ceiling), and even the 0.6B model surges by $+58.0$\pp{} [40.6, 74.7] to 86.5\%. \emph{Third}, expanding distractors 50$\times$ to $|C|=10{,}000$ retains 82.9\% Recall@3 and $+26.0$\pp{} [11.8, 42.0] macro gain (63.9\%) with \textbf{0/20 negative false positives} at every scale. \emph{Finally}, dedicated \textsc{SeACo-Paraformer} improves by only $+7.3$\pp{} to 17.0\% even with oracle hotwords, confirming that open-vocabulary BPE prompting is essential for genuinely novel Latin-script coinages.

\subsection{Stress-testing weak titles on the Chinese archive}\label{s:transfer}
\begin{table*}[t]
\centering\tablefont
\begin{tabular*}{\linewidth}{@{\extracolsep{\fill}}lrrrrrrr@{}}
\toprule
Input or policy & Hits & Missed & Extra & Catalog KER & Chinese MER & FP /75 & Prompted clips\\
\midrule
No prompt &31&225&2&82.85\%&4.50\%&0&0\\
Automatic title spans &33&205&5&76.64\%&4.47\%&0&372\\
Spelling, own trigger &59&168&8&64.23\%&4.36\%&1&225\\
Spelling, matched trigger &66&158&18&64.23\%&4.53\%&1&303\\
Phonetic ranking &76&138&9&53.65\%&4.53\%&1&303\\
Phonetic with fallback &73&156&4&58.39\%&\best{4.30\%}&1&303\\
\midrule
Title and show notes &46&177&7&67.15\%&4.31\%&0&433\\
Fixed 31-name list &92&111&92&74.09\%&4.69\%&1&433\\
Same list with count safeguard &92&112&14&\best{45.99\%}&4.31\%&1&433\\
\bottomrule
\end{tabular*}
\caption{\textbf{Chinese archive, Qwen3-ASR-1.7B.} Hits refer to 151 brand opportunities. Missing and extra names cover 274 occurrences from the broader 31-name list. The lower block has access to additional metadata or a privileged shortlist. A short list with a post hoc safeguard is a strong comparator when the relevant inventory is known.}\label{t:archive}
\end{table*}

\lead{Coverage changes across sources}
The automatic title rule passes the target in 72/80 selected reviews but only 10/151 archive opportunities. Its archive gain is two hits, with six recoveries and four losses. Reviewing more of the episode metadata helps (\tab{t:archive}). We evaluate retrieval on a static union of 175 names that deliberately contains the 31 archive targets. We do not apply a date filter, as 55 archive clips lack publication dates. This is a candidate-selection experiment.

\begin{figure}[t]
\centering
\includegraphics[width=\linewidth]{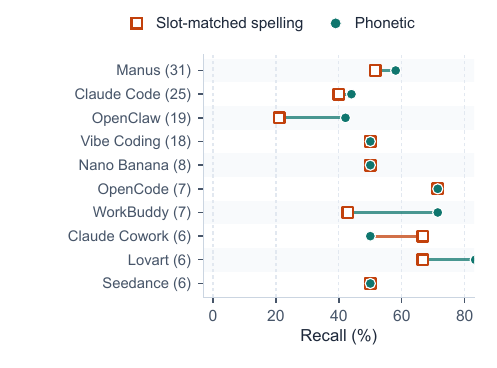}
\caption{\textbf{Who benefits from phonetic retrieval?} Archive names with at least six opportunities. Both rankers use identical clips and slot counts. Coincident markers indicate tied recall.}\label{f:archive}
\end{figure}

\lead{Fewer errors under a matched trigger}
The phonetic rule retries 303 clips, compared with 225 using spelling alone. The uncontrolled comparison attributes 17 additional hits to the full policy. Matching the 303 clips and 788 candidate slots reduces the gain to ten hits, 12 recoveries and two losses. Of the 12 recoveries, nine follow a change from absence to presence of the target in the prompt. For the other three, both prompts already contain the name. Among the 149 retries with identical prompt strings, five transcripts differ but none changes a catalog count. The matched conditions use 2,418 and 2,404 raw prompt subwords for spelling and phonetic retrieval, respectively.

Names respond differently (\fig{f:archive}). \term{OpenClaw} moves from 4/19 to 8/19 and \term{Clawdbot} from 1/3 to 2/3. \term{Claude Cowork} falls from 4/6 to 3/6. The paired improvement is 6.62 points [1.61, 12.12] by episode group. When resampling eight source families the interval widens to [$-1.02$, 14.58]. One family contributes eight of the ten net gains. Excluding it leaves 48 versus 50 hits in 101 opportunities. Catalog KER still decreases from 63.64\% to 52.41\% on the remaining 187 occurrences. On the review panel, switching from matched spelling to phonetic ranking adds just one, three and one hits for Turbo, 0.6B and 1.7B. All three intervals touch or cross zero.

\lead{Fallback trades recall for transcript quality}
A guard accepts a retry only when it adds a prompted name, preserves existing prompted names and passes length and repetition checks. In the archive it keeps 83/303 retries, costs three hits and reduces extra mentions from nine to four. A different safeguard applied to the privileged 31-name list reverts just three transcripts with four or more distinct catalog names. This removes 78 extra mentions while preserving all 92 designated hits. Both rules are diagnostic. A real discussion listing several products could trigger the same check.

\section{Mechanism disentanglement: competition and phonetic deviation}\label{s:controlled}
To isolate the causal mechanisms behind candidate interference and acoustic variability, we complement our observational benchmarks with three controlled probes: newly coined synthetic pairs (\secref{s:synth_sub}), single-project competitor swaps on real speech (\secref{s:voices}), and L2 phonetic-deviation strata (\secref{s:accent}).

\subsection{Controlled spelling competition on synthetic speech}\label{s:synth_sub}
We construct 32 pairs of coined product names after freezing all models, assigning \emph{incumbent} and \emph{entrant} roles via a seeded coin flip. The two spellings in each pair differ in their initial letter while sharing a stem ending and familiar product suffix. Groups of four pairs define eight disjoint topics, synthesized across four English voices and two carrier sentences (512 distinct waveforms; synthesis and adapter details in Appendix~\ref{a:other}). Every condition within a topic uses the exact same eight-name prompt for both sides of all four pairs, without utterance-specific oracle selection.

The stale list contains the four local incumbents and four incumbents from another topic. Refresh substitutes the four entrants for the remote names, keeping local incumbent slots unchanged. A reverse condition reverses the refreshed ordering. A wrong-topic control supplies all eight names from the remote topic. We also decode without a prompt. Each checkpoint produces $512\times5$ transcripts.

\begin{figure*}[t]
\centering
\includegraphics[width=\textwidth]{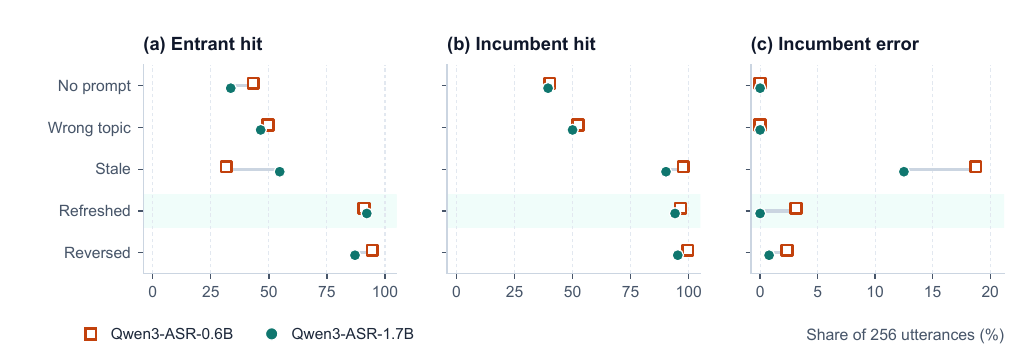}
\caption{\textbf{One-letter competitors on 512 synthesized utterances.} (a) Entrant and (b) incumbent recall. (c) Fraction of entrant clips containing the paired incumbent, whether or not the entrant also occurs. The refreshed list includes both spellings. Reversal changes only order. The wrong topic contains neither. Each point scores 256 clips.}\label{f:synth}
\end{figure*}
\begin{table}[t]
\centering\tablefont
\begin{tabular*}{\linewidth}{@{\extracolsep{\fill}}llrrr@{}}
\toprule
Model & Prompt & Entrant & Incumbent & Extra\\
\midrule
0.6B & None &111&103&0\\
 & Wrong topic &127&134&67\\
 & Stale &81&250&117\\
 & Refreshed &233&247&15\\
 & Reversed &242&255&7\\
\midrule
1.7B & None &86&101&0\\
 & Wrong topic &119&128&0\\
 & Stale &140&231&32\\
 & Refreshed &236&241&1\\
 & Reversed &223&244&2\\
\bottomrule
\end{tabular*}
\caption{\textbf{Controlled list substitution.} Entries are hits out of 256 per role. Extra counts all excess occurrences of any of the 64 names over all 512 clips.}\label{t:cloud}
\end{table}

\lead{Errors caused by close spellings}
Consider \term{PoraPeak} and \term{BoraPeak}. Before refresh only the first spelling appears in the topic list. After refresh the model must distinguish both from audio. We score contiguous full names with case and separator folding. For 1.7B, entrant recall rises from 140/256 to 236/256, a gain of 37.50 points [24.22, 51.17] with the 32 pairs as clusters. Mentions of the paired incumbent on entrant clips fall from 32 to zero (\fig{f:synth}). For 0.6B the gain is 59.38 points [46.48, 71.49], but stale entries also depress recall below the no-prompt baseline. The smaller model writes the paired incumbent on 48 entrant clips before refresh and eight after it.

\questionhead{What happens to incumbents?}
On incumbent utterances the change is $+3.91$ points [$-0.78$, 10.16] for 1.7B and $-1.17$ [$-5.08$, 1.56] for 0.6B. Neither interval rules out some harm. The fresh list also changes the decoder's general preference for compound spellings. Even the unrelated prompt improves entrant recall over the unprompted condition on both models (\tab{t:cloud}). Reversing the refreshed list costs 1.7B thirteen entrant hits but adds nine on 0.6B. List order and the spelling patterns of irrelevant entries belong in the control design.

Exact rendering remains harder. The 1.7B model writes only 142 of the 256 entrants exactly under fresh prompting, compared with 236 under permissive scoring. The synthetic task measures a spelling intervention within a specified generator and list design. It cannot substitute for natural variation across speakers.

\subsection{Separating target and competitor availability}
The topic experiment introduces four entrants simultaneously. It cannot isolate the cost of a single close competitor. We therefore use a second experiment in which the two members of each pair occupy two dedicated slots. We independently replace each slot with a filler from a different pair. The other six slots remain fixed. We draw two filler sets and evaluate each in forward and reverse order. The resulting lists are shared across both spoken members of each pair. This label-aware test measures a controlled effect conditional on knowing the relevant pair.

Let $Y_{ab}$ denote the fraction of clips containing the spoken target when it is present ($a=1$) or absent ($a=0$) and its competitor is present ($b=1$) or absent ($b=0$). We average over filler set and order within each clip. The interaction
\begin{equation}
 I_Y=(Y_{11}-Y_{01})-(Y_{10}-Y_{00})
 \label{eq:interaction}
\end{equation}
measures how much the competitor changes the marginal benefit of supplying the target. We also compute this contrast for the probability of writing the competitor. A transcript containing both counts toward both outcomes. The same two slots can change the destination of a mistake without changing how often a mistake occurs. We group all variants, voices and frames by the 32 spelling pairs for uncertainty estimates.
\begin{figure*}[t]
\centering
\includegraphics[width=\textwidth]{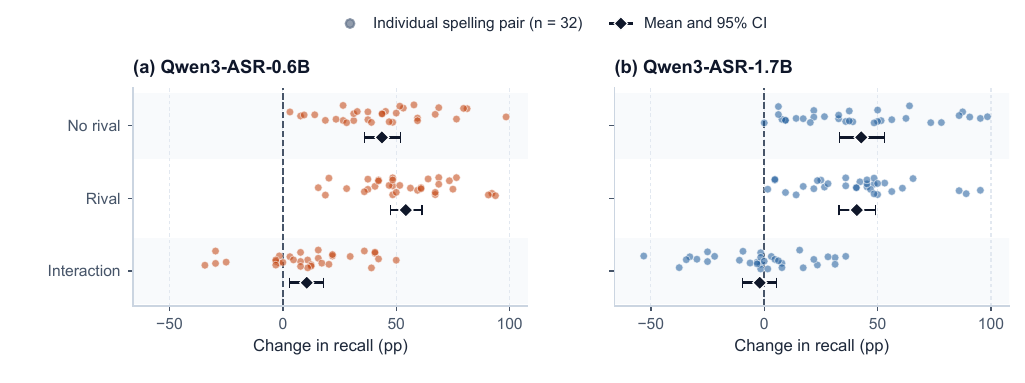}
\caption{\textbf{Adding the intended spelling can have different effects across pairs.} Each dot averages both members of one pair over four voices, two frames, two sets of fillers and both orders. Rows show the effect of adding the target with no rival, with the rival present, and the second effect minus the first. Vertical jitter separates points. Intervals resample pairs.}\label{f:pairs}
\end{figure*}
\begin{table}[t]
\centering\tablefont
\begin{tabular*}{\linewidth}{@{\extracolsep{\fill}}llrrrr@{}}
\toprule
Model & Slots & Hit & Exact & Rival & Extra\\
\midrule
0.6B & Neither &49.56&10.06&0.00&17.48\\
 & Rival &38.96&14.55&19.53&45.12\\
 & Target &93.26&61.67&0.00&4.20\\
 & Both &93.21&74.27&1.61&3.47\\
\midrule
1.7B & Neither &49.41&11.67&0.00&0.83\\
 & Rival &51.51&21.97&18.21&23.68\\
 & Target &92.19&51.03&0.00&0.00\\
 & Both &92.33&57.23&0.93&0.93\\
\bottomrule
\end{tabular*}
\caption{\textbf{Independent substitutions in two slots.} Percentages over all 512 recordings. Extra counts occurrences beyond the intended one per 100 clips, including repetitions and filler names. Each row averages four prompt variants per clip.}\label{t:factor}
\end{table}

\lead{A positive interaction can reflect a worse baseline}
The smaller model gains 43.70 points from adding the target without a competitor and 54.25 points with one. Its interaction is $+10.55$ points [3.08, 17.82] (\fig{f:pairs}). The apparent benefit of facing a rival has a simple explanation. With the target absent, introducing its rival reduces recall by 10.60 points. With the target present, recall changes by just $-0.05$ points. The larger contrast arises because the starting condition is worse (\tab{t:factor}).

The interaction on 1.7B is $-1.95$ points [$-9.47$, 5.32]. Yet supplying only the rival elicits that rival on 18.21\% of recordings. Supplying both reduces the rate to 0.93\%. Even when a close competitor has little detectable effect on aggregate recall, it can change which name appears in an erroneous transcript.

\lead{Dependence on presentation}
Reversing a list changes the binary hit decision on 11.28\% of 1.7B comparisons and 12.70\% of 0.6B comparisons. These rates average over matched recordings and all four cells. Changing the filler set and slot permutation together changes 11.82\% and 16.70\% of decisions. We retain four 0.6B generations that reach the 64-token limit, all in conditions without the intended spelling. Every 1.7B sequence ends normally.

\begin{figure*}[t]
\centering
\includegraphics[width=\textwidth]{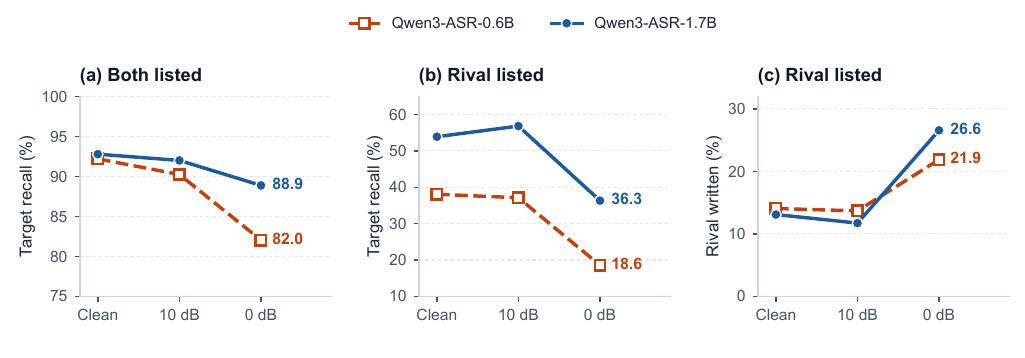}
\caption{\textbf{Masking the speech changes the cost of an incomplete list.} Each point covers the same 512 waveforms. Panel (a) supplies both names. Panels (b) and (c) use the same outputs when the list contains the rival but omits the target. Neither name need appear in an output. The vertical scales differ. Labels mark values at 0\,dB.}\label{f:noise}
\end{figure*}
\subsection{What if the speech is harder to hear?}
For each waveform we randomize Fourier phases while retaining its magnitude spectrum. We mix the resulting noise at 10 or 0\,dB signal-to-noise ratio, measured over the entire padded waveform. We use the same noise realization for both levels, all prompts and both models. We scale the mixture down if its absolute peak exceeds 0.99. The analysis uses only the first filler draw in forward order at every level, including the clean comparison. Its clean rates can therefore differ from the four-variant means in \tab{t:factor}. We retain one truncated 0.6B decode with neither name at 10\,dB. This intervention tests masking. It does not simulate a speaker mispronouncing an unfamiliar name.

For 1.7B, recall with both names falls by 3.91 points [0.39, 7.03] from clean to 0\,dB. When the target is missing but the rival remains, it falls by 17.58 points. Consequently the advantage of adding the target \emph{increases} by 13.67 points [6.45, 21.29] even as absolute accuracy declines (\fig{f:noise}). For 0.6B this advantage increases by 9.38 points [0.39, 19.14]. At 0\,dB the larger model writes the rival on 26.56\% of clips with only the rival supplied, compared with 3.91\% when both are present. The cost of presenting the wrong alternative depends on acoustic conditions.

\subsection{Single-project competitor swaps: OpenClaw, Clawdbot, and Moltbot}\label{s:voices}
An external update can place a correct spelling directly alongside an acoustically stronger rival. To examine this failure mode in natural speech, we evaluate additional public and archive recordings of \term{OpenClaw}, \term{Clawdbot}, and \term{Moltbot}---three successive names for a single project.

\begin{figure*}[t]
\centering
\includegraphics[width=\linewidth]{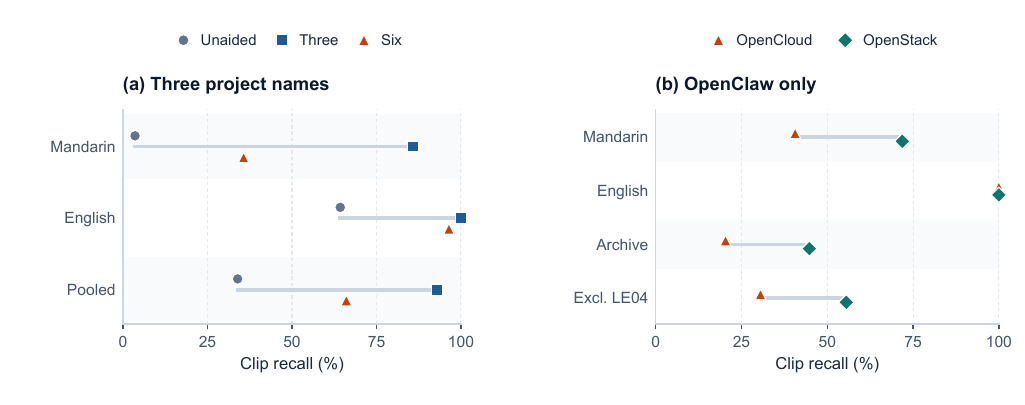}
\caption{\textbf{Competition for a name.} (a) Qwen3-ASR-1.7B, all three names, earliest eligible clip per source and target. (b) Only \term{OpenClaw}. Replacing a single candidate in the same slot changes the Mandarin results even at a fixed list length. The archive uses all 86 positives. The last row removes 50 from one episode. Values average two orders.}\label{f:competitors}
\end{figure*}

\lead{A constant list}
We test a recognizer with no list, three other technology names, three plausible competing spellings, the three project names alone, or all six names and competitors. Each list is constant across languages, episodes and negative clips. We reverse it and average both decisions on each clip. The question is whether the output contains the complete intended name, ignoring case, spaces and hyphens.

The public sample contains 44 Mandarin and 61 English clips. We set aside four Mandarin clips with uncertain voice provenance. To limit repetition, we keep the earliest remaining example per recording and target and one negative per recording when available. This leaves 28 positives per language from 46 publisher labels in total, plus 33 negatives. Publishers can share a voice or a source.

\begin{table}[t]
\centering\tablefont
\begin{tabular*}{\linewidth}{@{\extracolsep{\fill}}lrrrrr@{}}
\toprule
Model & None & Topic & Rivals & Names & Six\\
\midrule
1.7B &19&12&13&52&37\\
0.6B &14&6&3.5&52&38.5\\
Turbo &17&18.5&17&45&35.5\\
\midrule
1.7B &0&0&0&1&0\\
0.6B &0&0&0&1&0.5\\
Turbo &0&0&0&0&0\\
\bottomrule
\end{tabular*}
\caption{\textbf{Fixed lists on public clips.} Top, hits out of 56 positives. Bottom, clips with any project name among 33 negatives. A half indicates an order average. Topic cues alone can lower recall.}\label{t:names}
\end{table}

\lead{What the average conceals}
For the 1.7B model, the three names add 58.9\pp{} over unaided recall (95\% publisher bootstrap interval 47.0 to 70.6; \tab{t:names}, \fig{f:competitors}a). Only 40 of 56 outputs reproduce exact case and spacing. Rejecting outputs with all three names leaves 51 folded hits. Adding rivals costs 26.8\pp{} (18.1 to 36.6). For \term{Clawdbot}, none of 17 unprompted outputs match. The three names recover 14. The six entries recover 7.5. Of 15 English \term{OpenClaw} clips, all already match unaided. Only one of 16 Mandarin examples does. Language, production, publisher and pronunciation vary together.

\lead{One matched replacement}
The six-entry condition changes both content and length. We therefore replace only \term{OpenCloud} with \term{OpenStack}, preserving the other five strings, order and number of Qwen tokens. Among the 16 Mandarin \term{OpenClaw} clips, hits rise from 6.5 to 11.5 and occurrences of \term{OpenCloud} fall from 8.5 to 3 (\fig{f:competitors}b). The original and repeated unaided transcripts agree on all 221 clips for each Qwen model. This follow-up isolates the effect of substituting these two strings. Their frequencies, meanings and phonetic proximity may all matter.

\lead{A difficult archive}
In a separate Chinese podcast sample, the 1.7B model writes \term{OpenCloud} on 66 of 86 positive clips and never produces \term{OpenClaw} unaided. The three project names recover 77, with 2.5 false alarms on 30 controls. The 0.6B model recovers all 86 but produces 9 false alarms. With six entries, switching the competitor raises recall from 17.5 to 38.5 hits for 1.7B and from 17.5 to 69 for 0.6B. Removing the most frequent episode leaves 11 versus 20 hits in 36 clips for 1.7B. A single competing entry explains part of the failure even after this exclusion.

The archive was screened with earlier transcriptions and may overrepresent hard examples. A coarse listening pass also suggests considerable variation in the vowel of the final syllable (Appendix~\ref{a:new}). A within-script comparison can control more of this variation.

\subsection{Reading the same rare word under L2 phone deviations}\label{s:accent}
Whereas web reviews vary simultaneously across language, topic, speaker, and microphone, L2-ARCTIC~\citep{zhao2018} allows us to hold the carrier sentence and rare target word strictly fixed across readers while stratifying by expert phone-tier annotations.

\begin{figure*}[t]
\centering
\includegraphics[width=\linewidth]{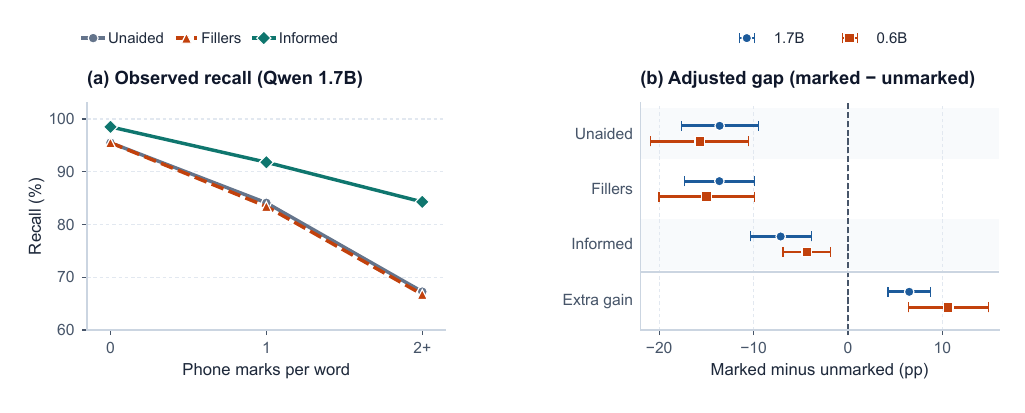}
\caption{\textbf{Changing the list on the same recording.} (a) Rare-word recall for Qwen3-ASR-1.7B by count of phone annotations. (b) Adjusted difference between marked and unmarked words, with reader and sentence-position effects. The final row is the change in this difference when the target replaces a filler. Bars show approximate 95\% reader jackknife intervals.}\label{f:readers}
\end{figure*}

\lead{Matched positions}
We decode all 3,599 annotated clips from 24 readers with six first-language backgrounds. For our word analysis we require a common script read by at least 20 people, aligned text and an unambiguous word position. We obtain 11,362 opportunities in 99 scripts. Of these, 1,706 have a word frequency below 4 on the English Zipf scale \citep{speer2022}. These rare observations cover 69 distinct words at 72 positions in 49 scripts.

For each rare position we mark whether the phone tier contains a substitution, deletion or addition within the word. Of 1,706 observations, 733 have no mark, 585 have one and 388 have at least two. Marks describe deviations under the corpus protocol. They do not directly measure intelligibility.

\lead{A fixed list across readers}
In addition to unaided decoding, each of the 1,164 eligible recordings receives two lists of eight words. The control contains absent fillers. We replace slots with eligible rare reference words to form the informed list. All readings of the same script receive the same two lists. Decisions about list membership never use phone annotations. Obtaining this list in practice would require external information about the text.

\begin{table}[t]
\centering\tablefont
\begin{tabular*}{\linewidth}{@{\extracolsep{\fill}}llrrr@{}}
\toprule
Model & Metric & None & Fillers & Informed\\
\midrule
1.7B & Recall &85.2&84.8&\best{93.0}\\
& WER &5.80&5.95&\best{4.54}\\
0.6B & Recall &81.3&80.8&\best{94.4}\\
& WER &7.34&7.43&\best{5.03}\\
\bottomrule
\end{tabular*}
\caption{\textbf{An informed eight-word list.} Recall scores 1,706 rare positions. WER covers all 11,150 words in the 1,164 prompted clips. All numbers are percentages. Full-set unaided WER on 33,996 words is 5.19 and 6.82, respectively.}\label{t:readers}
\end{table}

\lead{What changes}
On the 1.7B model, replacing fillers recovers 140 rare observations and loses one (\fig{f:readers}a). The paired improvement is 8.15\pp{} (95\% reader bootstrap interval 6.09 to 10.39). The gain is 3.00\pp{} for unmarked observations and 12.02\pp{} for marked ones. Among words with multiple annotations, unaided recall is 67.3\% and informed recall is 84.3\%. It remains below the unmarked unaided rate of 95.5\%. Whole-sentence WER also falls (\tab{t:readers}).

\lead{Holding reader and position fixed}
We estimate a linear probability model
\begin{equation}
 Y_{ij}=\alpha_i+\lambda_j+\beta M_{ij}+\epsilon_{ij},
\end{equation}
where $i$ indexes the reader, $j$ the word position within a given script, and $M$ any phone mark. For unaided recognition the adjusted marked gap is $-13.6$\pp{} for 1.7B and $-15.7$\pp{} for 0.6B. On the 9,656 higher-frequency observations these gaps are $-3.6$ and $-4.2$\pp{}.

Using the paired change from filler to informed recognition as $Y$ gives an adjusted extra gain of 6.50\pp{} for marked words in 1.7B (4.24 to 8.75) and 10.62\pp{} for 0.6B (6.39 to 14.86). For 1.7B the coefficient ranges from 5.79 to 7.03\pp{} across leave-one-script-out fits. An edit-aligned match gives the same rare-word estimates as checking for the word anywhere in the transcript.

Holding the waveform fixed, external lists deliver their largest marginal recovery precisely on acoustically deviated realizations, narrowing---though not fully closing---the recall gap relative to canonical pronunciations.

\section{External lexicons vs.\ parameter updates and streaming history}\label{s:duo}
The preceding sections treat the recognizer as strictly frozen and vary an external curated catalog. We conclude our empirical investigation by contrasting external prompting against two alternative adaptation routes: lightweight LoRA parameter updates on held-out speakers (\secref{s:lora_sub}) and streaming vocabulary extraction from earlier speech transcripts (\secref{s:books}).

\subsection{Case study: when iPhone Duo sounds like iPhone 12}
To compare external retrieval against parameter adaptation on an acoustically confusable real launch, we assemble 42 positives (24 Mandarin, 18 English) mentioning \term{iPhone Duo}, 22 related negatives, and 15 matched controls mentioning \term{iPhone 12}, disjoint from Horizon~49.

The 1.7B model recognizes 20/42 names without prompting, including only 4/24 in Chinese. Title spans alone yield 38/42. A title-first policy matches the 175-entry catalog, falling back to phonetic retrieval when no catalog string is found in the title. It recognizes 40/42, including 22/24 in Chinese, and preserves all 15 older model mentions. Neither Qwen size inserts Duo into the 37 non-Duo clips. Pure phonetic retrieval yields only 28/42 on 1.7B and produces \term{iPhone 12} in ten of the 42 positives. Retrieving alternatives close to a mistaken first pass can reinforce its error.

\subsection{A controlled product-name substitution}
Automatic retrieval changes list length and rank. We therefore replay all recordings with a fixed list of four \term{iPhone} names. One slot contains \term{Duo} or a substitute. A second contains \term{12} or a substitute. We use two filler sets in both orders (Appendix~\ref{a:factor}), giving 16 prompts and one independent unaided baseline. Within each model, every nonempty list has the same raw prompt token count. The list is identical for all recordings in a condition. We score both names on every clip, then average each clip over the four list variants in its cell. We resample publishers rather than counting each variant as an independent example.

\begin{figure*}[t]
\centering
\includegraphics[width=\textwidth]{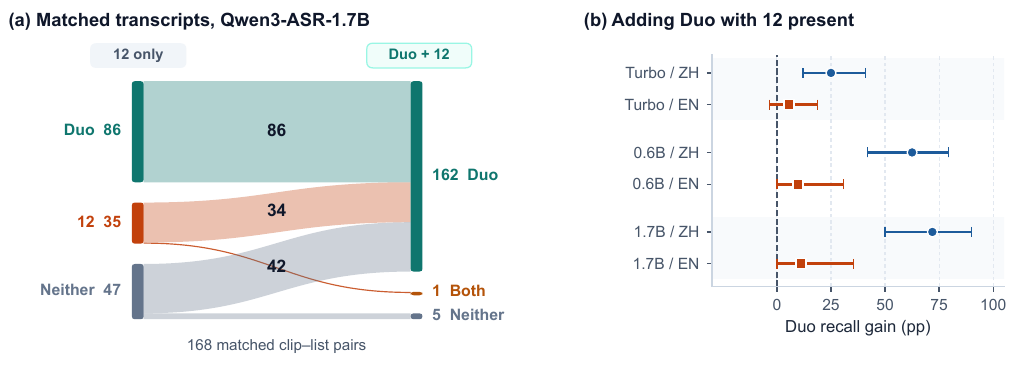}
\caption{\textbf{The effect of adding iPhone Duo while retaining iPhone 12.} (a) Each of 42 Duo recordings contributes four paired outcomes. Ribbon widths count list variants on the same recording. Both means that the output mentions both products. Neither means it mentions neither in full. (b) Each recording has unit weight after averaging over lists. Intervals resample publishers. The groups comprise 24 Chinese and 18 English clips. Eight English clips come from one event.}\label{f:device}
\end{figure*}
\begin{table*}[t]
\centering\tablefont
\begin{tabular*}{\linewidth}{@{\extracolsep{\fill}}llrrrrrr@{}}
\toprule
& & &\multicolumn{4}{c}{Which names are supplied?} &\\
\cmidrule(lr){4-7}
Model & Written name & Unaided & Neither & 12 only & Duo only & Both & Interaction (pp)\\
\midrule
Turbo & Duo &66.67&63.10&54.76&80.95&71.43&$-1.19\ [-11.90,9.29]$\\
 & Twelve &2.38&13.10&33.93&1.79&16.07&$-6.55\ [-20.63,6.58]$\\
\addlinespace[3pt]
Qwen 0.6B & Duo &57.14&57.14&56.55&96.43&96.43&$+0.60\ [-1.43,2.63]$\\
 & Twelve &0.00&0.00&4.76&0.00&0.60&$-4.17\ [-9.21,-0.45]$\\
\addlinespace[3pt]
Qwen 1.7B & Duo &47.62&51.79&51.19&97.02&97.02&$+0.60\ [-1.52,2.70]$\\
 & Twelve &21.43&5.36&20.83&0.00&0.60&$-14.88\ [-26.56,-5.61]$\\
\bottomrule
\end{tabular*}
\caption{\textbf{What gets written when the speaker says iPhone Duo?} Each cell is a percentage of 42 positive recordings, averaged over list variants. Neither supplies four alternatives. Twelve is a mistaken full-name mention on this set. The same transcript can contain both names. Interactions follow Eq.~\ref{eq:interaction} with 19 publisher clusters.}\label{t:both}
\end{table*}

\questionhead{Does the older name compete?}
With Duo on the list, adding 12 reduces Turbo recall by 9.52 points [$-20.31$, $-1.16$] and increases Twelve mentions by 14.29 points [4.72, 26.67]. Mean Duo recall is unchanged for both Qwen sizes (\tab{t:both}). These conditional changes answer a different question from the interaction in Eq.~\ref{eq:interaction}. The latter asks whether adding Duo helps more when 12 is already present. For Duo recall, the interaction intervals include zero on all three models.

\lead{Where errors go}
For 1.7B, adding Duo with 12 already on the list raises Duo recall by 45.83 points [24.51, 70.24]. The estimated gain is 71.88 points on Chinese and 11.11 on English clips (\fig{f:device}). Source, speaker, language and recording conditions vary together. Removing the launch clips leaves ten English examples and raises the English estimate to 20.00 points. We cannot attribute this contrast to pronunciation alone.

Of 35 clip--list combinations with an incorrect Twelve mention before adding Duo, 34 switch to Duo alone and one contains both. These 35 combinations come from 13 recordings. Among the 47 combinations that previously mentioned neither, 42 switch to Duo. The remaining 86 already matched Duo and retain it.

\lead{A name in the transcript can be a copied prompt}
Ten of the 35 outputs that included Twelve contained all four candidates. So did the one output with both names after the update. A post hoc rule that falls back to unaided decoding whenever all four candidates appear leaves a Duo gain of 45.24 points [24.17, 69.32]. The estimated interaction for writing Twelve on Duo clips changes from $-14.88$ points to $-10.12$ [$-18.06$, $-4.02$]. These outcomes include copying as well as plausible acoustic substitutions.

\questionhead{What counts as a false insertion?}
A Chinese speaker uses the short form \term{Duo} on one of the 22 fragment controls. The 0.6B system expands it to \term{iPhone Duo} on all eight lists containing the full name, and on none of the eight without it. The longer name may be useful in a search index. It is an insertion under our verbatim criterion.
\lead{Older product controls}
All three systems retain all 15 Twelve clips with both names supplied. These come from just four publishers. Seven English clips share one Apple event. Eight additional Chinese Twelve clips from one other publisher were already used in earlier work and are evaluated separately. With both names, Turbo, 0.6B and 1.7B average 7.75, 6 and 8 hits out of eight. These controls constrain one kind of interference. They cannot rule out harm to other names.

\subsection{Can a small update replace a prompt?}\label{s:lora_sub}
We also train a rank-four LoRA adapter~\citep{hu2022} on three Chinese examples (15.45 seconds) and three replay clips from the Chinese archive. Archive scores use only the frozen base model. For the adapter evaluation, we exclude training publishers and clips uploaded before September 11, 2026. This leaves 29 later positives and 13 negatives. An oracle prompt with the single correct product name estimates how much room remains for a learned update. The seven-item condition contains the target and six related names.
\begin{table}[t]
\centering\tablefont
\begin{tabular*}{\linewidth}{@{\extracolsep{\fill}}llrrr@{}}
\toprule
Prompt & Model & Chinese & English & All\\
\midrule
None & Base &3/20&7/9&10/29\\
 & Adapter &9/20&7/9&16/29\\
Seven names & Base &17/20&8/9&25/29\\
 & Adapter &18/20&8/9&26/29\\
Target only & Base &19/20&9/9&28/29\\
 & Adapter &19/20&9/9&28/29\\
\bottomrule
\end{tabular*}
\caption{\textbf{Later product mentions.} Qwen 1.7B, hits on later clips from held-out publishers. The single-name prompt is privileged. The five adapter seeds give the same target decisions.}\label{t:adapter}
\end{table}

We ran seeds 1213--1217 with different initializations and example orders. All five adapter checkpoints give the same target decisions. Relative to the base, all six additional unaided hits are in Chinese. The paired gain is 20.69 points [6.90, 34.48] across the 29 positives after averaging seeds and resampling 14 publishers. The gain falls to one hit with seven candidates and vanishes with the target alone (\tab{t:adapter}). The 13 negatives show no target insertion. The seeds test optimization variability on a fixed split. They provide no evidence of transfer to other products.

\subsection{Which part of a small update transfers?}
The product case cannot distinguish learning a spelling from a general preference for product names. We use the 32 synthetic pairs to control which name receives training. Each of four complementary assignments selects 16 pairs, with one member of each selected pair taught. For every possible test name, exactly one assignment teaches it, one teaches its competitor and two teach neither. We average the two latter assignments. This controls the number of training examples even when the evaluated pair is absent.

Each adapter receives 32 recordings, two per taught name. The American English voices read the first sentence frame. Evaluation uses two different British English voices and the second frame, for 128 held-out recordings. We repeat all four assignments with two optimization seeds. All adapters and the frozen 1.7B base see identical test audio, once unaided and once with the corresponding eight-name topic list. We average outcomes over assignments and seeds for each recording before computing differences by name pair.

\begin{table}[t]
\centering\tablefont
\begin{tabular*}{\linewidth}{@{\extracolsep{\fill}}lrrrr@{}}
\toprule
&\multicolumn{2}{c}{No list}&\multicolumn{2}{c}{Topic list}\\
\cmidrule(lr){2-3}\cmidrule(l){4-5}
Training exposure&Hit&Exact&Hit&Exact\\
\midrule
Frozen base&30.47&0.00&92.97&59.38\\
Neither member&54.49&48.44&97.66&97.27\\
Competitor only&58.20&52.73&97.66&97.66\\
Target only&72.27&67.97&100.00&100.00\\
\bottomrule
\end{tabular*}
\caption{\textbf{Transfer across voices and sentence frames.} Percentages on the same 128 synthetic test clips. Training exposure is defined separately for each test target. All eight adapters have 1,261,568 trainable parameters.}\label{t:adapt}
\end{table}

\lead{Generalization beyond the taught words}
Without a list, training on other pairs raises recall from 30.47\% to 54.49\% (\tab{t:adapt}). The comparison of interest holds the update size fixed. Teaching the target instead adds 17.77 points [10.16, 25.78] in recall and 19.53 [11.91, 27.34] in exact spelling relative to teaching neither member. Teaching the competitor adds 3.71 recall points [$-2.34$, 10.35].

With a topic list the frozen base already exceeds unaided target training. Supplying the target in training as well as in the list gives perfect recall on this small set. The increment over training neither member is 2.34 points [0.00, 5.27]. The shared construction of all names and the common synthesizer make transfer unusually easy. The American and British voices also change together with the sentence frame. This experiment cannot attribute transfer separately to voice, sentence or pronunciation. Appendix~\ref{a:factor} gives the optimization details.

\subsection{Streaming rare-word recovery from earlier speech on LibriSpeech}\label{s:books}
When no curated catalog is available, a streaming ASR system may instead harvest rare words from earlier utterances in the same session. We evaluate this regime across both complete LibriSpeech test splits~\citep{panayotov2015} (5,559 utterances, 10.745 hours, 73 speakers, 177 chapters), where naturally recurring rare words appear in fixed chapter sequences.

\lead{Sources of previous text}
Within each chapter, segments are processed in ascending utterance order with histories reset at chapter boundaries. Eligible candidates are alphabetic words of at least four letters with English Zipf frequency below 4 in \texttt{wordfreq} 3.1.1~\citep{speer2022} (or absent from the table). Each prompt holds up to eight distinct candidates ordered by recency, strictly using utterances prior to index $j$:

\begin{points}
\item \textbf{Unaided.} Transcribe each recording independently with an English language tag.
\item \textbf{Predicted history.} Extract words from the preceding unaided transcripts. We never feed a prompted output back into the list.
\item \textbf{Reference history.} Extract words from earlier ground-truth transcripts. Update before each new utterance or only after blocks of eight. Both conditions assume an external source of corrections.
\item \textbf{Distractor history.} Replace each entry in the per-utterance reference list with a deterministic low-frequency word. Preserve the number of entries and their positions. A replacement can coincide with an actual word because its selection ignores the current transcript.
\end{points}

\lead{Evaluation}
We count each eligible reference word at most once per utterance. Of 11,854 such opportunities, 1,842 have a prior occurrence in that chapter. These form the recurring set. Of these, 946 appear in the immediate reference list and 601 in its blockwise counterpart. We separately examine 513 opportunities present in the immediate reference list but absent from the blockwise list to isolate update-lag effects directly.

WER pools edit counts over all 104,919 reference tokens. We report a second risk measure on 4,527 utterances with a nonempty immediate reference list and no listed word in their reference. All methods face these same negative examples. We resample the 73 speakers in paired draws. Appendix~\ref{a:reading} details normalization and the evaluation of repeated errors.
\begin{figure*}[t]
\centering
\includegraphics[width=\textwidth]{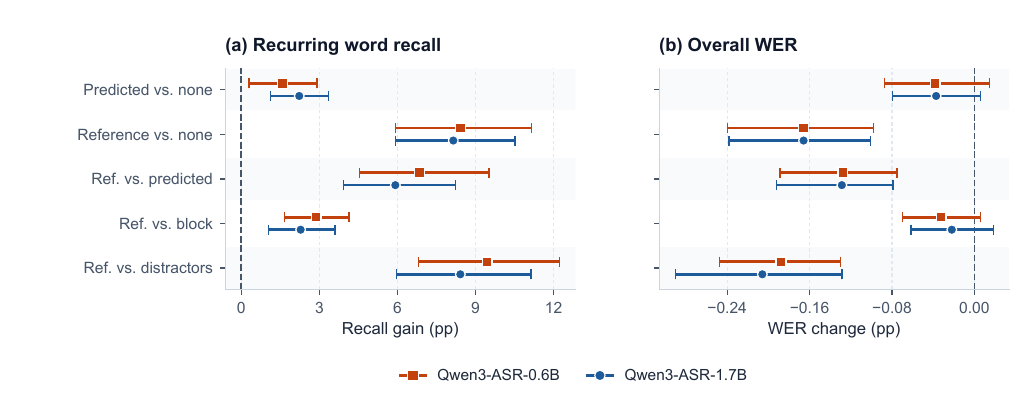}
\caption{\textbf{Past corrections improve recurring words more clearly than overall error.} The first condition minus the second is shown with 95\% paired intervals over 73 speakers. Positive is better for recall, negative is better for WER. Reference uses the immediately preceding history. Block updates occur only after each group of eight utterances.}\label{f:history}
\end{figure*}
\begin{table*}[t]
\centering\tablefont
\begin{tabular*}{\linewidth}{@{\extracolsep{\fill}}llrrrrrrr@{}}
\toprule
& & \multicolumn{3}{c}{WER (\%)} &\multicolumn{2}{c}{Recurring words} &\multicolumn{2}{c}{Immediate list}\\
\cmidrule(lr){3-5}\cmidrule(lr){6-7}\cmidrule(l){8-9}
Model & History & Clean & Other & Both & Hits /1,842 & Recall (\%) & Recent /513 & False /5,559\\
\midrule
0.6B & None &2.292&4.736&3.511&1,426&77.42&399&8\\
 & Distractors &2.322&4.749&3.533&1,407&76.38&394&7\\
 & Predicted &2.256&4.696&3.473&1,455&78.99&415&36\\
 & Reference every eight &2.231&4.530&3.378&1,528&82.95&401&20\\
 & Reference every time &2.185&4.511&3.345&1,581&85.83&479&40\\
\addlinespace[3pt]
1.7B & None &1.887&3.693&2.788&1,451&78.77&413&5\\
 & Distractors &1.902&3.758&2.828&1,446&78.50&411&5\\
 & Predicted &1.885&3.620&2.751&1,492&81.00&429&10\\
 & Reference every eight &1.828&3.464&2.644&1,559&84.64&413&7\\
 & Reference every time &1.811&3.437&2.622&1,601&86.92&478&12\\
\bottomrule
\end{tabular*}
\caption{\textbf{History replay on both complete LibriSpeech test splits.} Clean and Other denote test-clean and test-other. Recent counts hits when only the immediate reference history contains the target among the two reference policies. False counts clips containing at least one word from that same immediate list that is absent from the current reference, even if a system never received the word. This common risk set allows comparison across policies.}\label{t:books}
\end{table*}

\subsection{The accuracy of the source matters}
For 1.7B, predicted history adds 41 recurring word hits, or 2.23 points [1.11, 3.36], over the unaided model. Earlier reference text adds 150 hits, or 8.14 points [5.93, 10.52]. The difference between the two sources is 5.92 points [3.92, 8.23]. The smaller model gains 29 hits with predicted history and 155 with reference history (\tab{t:books}). An equally long list of distractors reduces the point estimate of recurring word recall on both models.

Both models make 174 fewer word edits with immediate reference history than with no prompt. The same change in the numerator corresponds to 0.166 WER points in either model. For 1.7B, using predicted history instead saves only 39 edits. The paired WER change of $-0.037$ points [$-0.080$, 0.006] is compatible with no change.

\subsection{Updating sooner can also introduce errors}
Relative to an eight-utterance cycle, immediate reference updates increase recurring recall by 2.28 points [1.06, 3.60] on 1.7B and 2.88 [1.67, 4.14] on 0.6B. The respective WER changes are $-0.022$ [$-0.062$, 0.018] and $-0.032$ [$-0.070$, 0.006] points (\fig{f:history}). On 1.7B the immediate policy improves 65 net hits in the 513 recently exposed opportunities but just 42 net hits over all 1,842. Faster updates can evict useful older entries as well as add new ones.

On the 4,527 negative utterances, immediate reference history makes 2,112 word edits compared with 2,070 under blockwise refresh. The WER increase on that subset is 0.051 points [0.007, 0.095]. The immediate list defines the subset and is advantaged on the complementary subset. These decompositions explain an aggregate change and should not be read as independent tests of generalization.
\subsection{How a prediction becomes a later mistake}
Recalling more rare words need not justify trusting a system's own history. We trace each predicted candidate to the most recent unaided transcript that supplied it. We flag a candidate if the corresponding earlier reference lacks it. If it is also absent from the current reference, repeating it counts as an error under our token rule. This test is sensitive to spelling conventions and imperfect references.

The 1.7B model has 3,780 such candidate--utterance combinations. In unaided output the flagged string occurs in 69. With predicted history it occurs in 124, with 56 new occurrences and one removal. For 0.6B, 67 become 151 out of 4,501 combinations. These denominators concern the model's own candidates. The last column of \tab{t:books} instead evaluates a common reference list. The two analyses measure different risks.

\begin{figure*}[t]
\centering
\includegraphics[width=\textwidth]{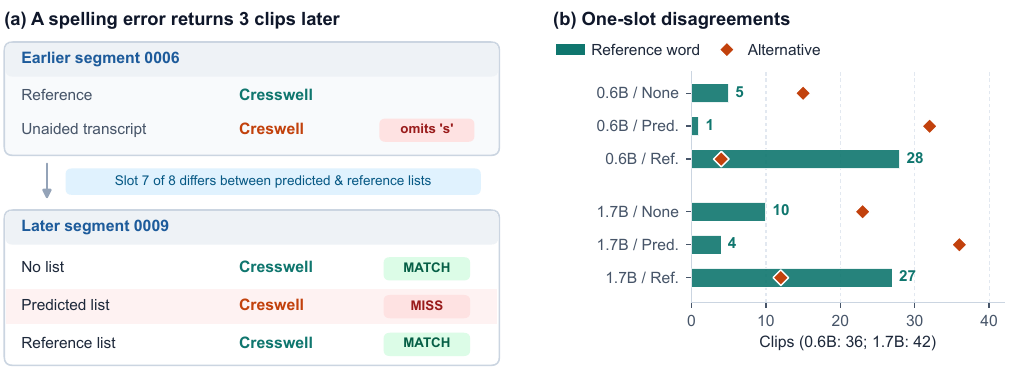}
\caption{\textbf{A single prior spelling can overturn a correct first pass.} (a) In LibriSpeech chapter 1836, the 1.7B unaided system omits an \emph{s} in segment 0006. In segment 0009 the two lists differ only in slot seven. The predicted list reintroduces that error. (b) Across selected one-slot disagreements, bars count writes of the current reference word and markers count writes of the alternative. Counts need not sum to the total. Subsets are model-specific.}\label{f:memory}
\end{figure*}

\lead{One changed slot}
An exploratory check restricts attention to lists of equal length that differ at exactly one position. For 1.7B there are 1,049 such utterances. On 42 of them the current reference includes the word in the corrected slot and excludes its predicted alternative. The full reference list recovers that word 27 times, compared with four for predicted history and ten unaided (\fig{f:memory}). The 42 cases cover 33 spellings from 26 speakers and were selected to expose a disagreement. They do not estimate its prevalence.

\subsection{How much corrected text is needed?}
We next replace the earlier prediction with its reference once per four utterances. For each origin $r\in\{0,1,2,3\}$ the source for utterance $j$ is its reference when $j\bmod 4=r$ and its independent unaided transcript otherwise. The source becomes available only after utterance $j$ has been processed. This intervention supplies no text for the current utterance. We replay all four origins, average per utterance and resample speakers. One quarter is a budget of selected transcripts. It is not a measure of annotation time.
Across the four offsets, selecting a quarter of the transcripts changes 1,082 subsequent lists on average (rounded). We reuse identical clip--list combinations, so the four runs require only 2,335 new decodes. Recurring word hits range from 1,511 to 1,532 across offsets, above the 1,492 obtained from predicted history alone.

The mean improvement over predicted history is 1.56 recall points [1.07, 2.10] and the change in WER is $-0.038$ points [$-0.053$, $-0.024$]. Correcting every earlier transcript still gains another 4.36 recall points [2.80, 6.24]. The replay assumes that corrections arrive in time for the next utterance. A queue of delayed edits could yield a different result.

\subsection{A fully automatic alternative}
If two recognizers retain the same spelling, it may be safer to reuse. We intersect the two independently predicted eight-word histories while preserving 1.7B order. A matched control draws the same number of positions from the 1.7B history and restores their original order. We fix one pseudorandom draw per utterance. These policies use neither previous reference text nor a current reference. They require a second recognizer, and the two checkpoints can make correlated errors. We evaluate the filtered lists on 1.7B as an exploratory follow-up motivated by the earlier error analysis.
\begin{table}[t]
\centering\tablefont
\begin{tabular*}{\linewidth}{@{\extracolsep{\fill}}lrrrr@{}}
\toprule
Source & Covered & Recall & WER & Repeats\\
\midrule
No history &0&78.77&2.788&69\\
Predicted &776&81.00&2.751&124\\
Random subset &673&80.84&2.749&110\\
Agreement &707&81.27&2.744&87\\
\midrule
One in four &826.75&82.56&2.713&102.25\\
All corrected &946&86.92&2.622&31\\
\bottomrule
\end{tabular*}
\caption{\textbf{Feedback policies on 1.7B.} Covered counts recurring targets present in the prompt out of 1,842. Recall and WER are percentages. Repeats counts writes of previously unsupported predictions absent from the current reference, using the same 3,780 opportunities throughout. One in four averages four offsets.}\label{t:agree}
\end{table}

Both filters present 36,101 entries across 5,330 utterances. Agreement retains 1,652 of the 3,780 flagged candidates, compared with 2,999 for random thinning. It also keeps 34 more recurring targets (\tab{t:agree}). Of those 3,780 opportunities, 87 result in a repeated error under agreement and 110 under random selection. The change in the repetition rate is $-0.61$ points [$-0.96$, $-0.33$].

The change in recurring recall relative to random selection is $+0.43$ points [$-0.35$, 1.26], with a WER change of $-0.005$ [$-0.025$, 0.015]. The clearest benefit is fewer repetitions of unsupported text. Even after filtering, the system still repeats more flagged words than unaided decoding (87 versus 69). The comparison is conditional on one random subset per clip and does not charge the cost of the second recognizer.

\section{Discussion and conclusion}\label{s:discussion}
\subsection{Practical tradeoffs in vocabulary refresh}
External lexical prompts deliver large entity-recall gains, but they also introduce concrete failure modes that aggregate target recall alone overlooks.

\lead{Prompt copying and catalog hygiene}
Supplying an overly broad candidate list degrades general transcription. In a stress test prompting Qwen3-ASR with all 49 Horizon~49 names simultaneously, the 0.6B model hits 60/80 targets but inserts 89 spurious catalog mentions (126.74\% $\mathrm{KER}_C$, with two generations reaching the length cap and copying 43--45 names), while the 1.7B model incurs 24.42\% $\mathrm{KER}_C$. Keeping prompts compact (e.g., Top-3 phonetic retrieval) and applying length/repetition guards is therefore essential to preserve transcript usability alongside entity recall.

\lead{Metadata coverage and competitor interference}
When reliable video titles or show notes are available, one-pass title extraction is fast and effective; when metadata coverage is sparse (as in our Chinese archive, where raw titles cover only 10/151 opportunities), title-free pinyin--Metaphone Top-3 retrieval bridges the gap cleanly. Across both regimes, however, a single phonetically close competitor (\term{OpenCloud} alongside \term{OpenClaw}, or \term{iPhone 12} alongside \term{iPhone Duo}) can erase half the gain of adding the target, underscoring why catalog pruning matters as much as catalog expansion.

\lead{Self-predicted history vs.\ verified lexicons}
In streaming long-form speech, feeding back unverified model predictions propagates initial spelling errors across subsequent utterances. Cross-model agreement filters much of this self-amplification at the cost of a second decoder, whereas reliable external spellings consistently outperform both self-predicted histories and lightweight LoRA adapters.

\subsection{Scope and limitations}
\lead{Operational eligibility vs.\ pretraining knowledge}
We define catalog eligibility operationally through public evidence dates rather than proprietary pretraining inventories. Consequently, our panels measure emerging-name behavior under realistic external-lexicon availability rather than true pretraining out-of-vocabulary rates.

\lead{Benchmark scope and annotation protocol}
The Horizon~49 calendar replay is launch-heavy (49 names, 80 positives), so the daily-versus-weekly contrast narrows under joint exclusions of same-day clips and prerelease reporting. While our eight-model cross-architecture evaluation demonstrates that the unaided ceiling holds across five independent paradigms---and sharpens to a 9.7--37.8\% unaided collapse versus 91.7\% title-free recovery on \textsc{PureCoinage-24}---the multi-period calendar schedule ablations ($P\in\{1,7,30,90\}$) cover Whisper-v3-turbo and Qwen3-ASR-0.6B/1.7B, while \textsc{SeACo-Paraformer} is evaluated under matched static, title-free Top-3, and oracle hotword conditions. Extending title-free prompting ablations to additional Audio-LLM families and profiling end-to-end two-pass latency (RTF) are natural next steps.

Short web-video annotations were prepared with AI-assisted screening and programmatic hash/consistency verification, without independent two-annotator double-blind transcription; a double-blind human audit (reporting inter-annotator Cohen's $\kappa$ and full-utterance MER/WER on the public review, breadth, and \textsc{PureCoinage-24} clips) remains open future work. All paired confidence intervals are cluster-bootstrapped and unadjusted across exploratory contrasts. Public LibriSpeech test splits and L2-ARCTIC (CC BY-NC 4.0) are used under their respective licenses, and our release packages supply source coordinates, audio digests, and full per-clip evaluation logs without redistributing copyrighted third-party audio (decode accounting and audit scope in Appendix~\ref{a:work}).

\subsection{Conclusion}
Our multi-architecture evaluation yields four actionable conclusions for emerging-name speech recognition:
\begin{points}
\item \textbf{Separate numeral formatting from lexical failure.} Context-free bilingual ITN collapses apparent 15--25\pp{} gaps among six autoregressive models into a shared 45--51\% unaided ceiling on mixed product names, whereas removing serial versions, letter acronyms, Mandarin homophones, and standalone mature brands in \textsc{PureCoinage-24} exposes a universal 9.7--37.8\% unaided collapse across all eight models with zero ITN lift.
\item \textbf{Title-free phonetic Top-3 retrieval unlocks near-oracle recall at scale.} Without video titles, pinyin--Metaphone Top-3 retrieval lifts Qwen3-ASR-1.7B to 85.9\% on Breadth~84 and 91.7\% on \textsc{PureCoinage-24} ($+53.8$\pp{}), scaling gracefully to 10,000 distractors with zero negative false positives and outperforming dedicated fixed-vocabulary hotword biasing (\textsc{SeACo-Paraformer}, 17.0\% even with oracle hotwords) by $>74$\pp{}.
\item \textbf{Refresh cadence matters most in the launch window, but competitor hygiene matters always.} Daily refresh yields $+10.8$\pp{} over 30-day cycles on Horizon~49, concentrated in the launch window; however, introducing a single phonetically close competitor or prompting an unpruned list can undo most of that benefit.
\item \textbf{Verified external lexicons dominate self-predicted histories and lightweight adapters.} Across 5,559 LibriSpeech utterances and held-out \term{iPhone Duo} voices, reliable external spellings outperform both self-predicted transcript histories and few-shot LoRA updates, highlighting compact, periodically pruned external catalogs as the highest-leverage intervention for frozen ASR deployments.
\end{points}

\phantomsection\pdfbookmark[1]{References}{refs}
\bibliographystyle{plainnat}
\bibliography{references}
\vspace{10pt}
\appendix
\section{Reproduction details}\label{a:methods}
\lead{Runtime and checkpoints}
The local runs use an NVIDIA GeForce RTX 3080 with 20\,GiB of memory. We decode Qwen models with Transformers 5.15.1, PyTorch 2.11.0, BF16 and scaled dot-product attention. Generation is greedy. Review runs use batch size 12 and a 224-token generation cap. Archive runs use batch size 24 and a 384-token cap. Whisper uses faster-whisper 1.2.1, CTranslate2 4.8.2, FP16 and a beam of five. We pad inputs to 30 seconds, suppress timestamps and batch equal prompt lengths together. Whisper receives hotwords through its decoder prefix.

We verified the local Whisper conversion against the digest in \href{https://huggingface.co/dropbox-dash/faster-whisper-large-v3-turbo/commit/0c94664816ec82be77b20e824c8e8675995b0029}{revision 0c946648}. Qwen snapshots are \href{https://huggingface.co/Qwen/Qwen3-ASR-0.6B-hf/commit/7f1569a48a89f3e3f4dc3a5c9d28bddd903bc76c}{7f1569a4} and \href{https://huggingface.co/Qwen/Qwen3-ASR-1.7B-hf/commit/bcd2b5b7f32b480ab5790554cfa8347f246a14f3}{bcd2b5b7} for 0.6B and 1.7B, respectively. Commit times identify reproducible model files.

\lead{Cross-architecture checkpoints, 10k scaling, and \textsc{PureCoinage-24}}
The five additional frozen baselines in \secref{s:crossarch} are evaluated with greedy decoding on identical 16\,kHz mono waveforms: \textbf{Whisper-large-v3} (1.55B, \texttt{openai/whisper-large-v3}, FP16), \textbf{SeACo-Paraformer} (0.22B, FunASR~1.4.3 \texttt{speech\_\allowbreak seaco\_\allowbreak paraformer\_\allowbreak large\_\allowbreak asr\_\allowbreak nat-zh-cn-16k-\allowbreak common-\allowbreak vocab8404-\allowbreak pytorch}, with hotwords injected via space-separated \texttt{hotword} strings), \textbf{SenseVoiceSmall} (0.23B, FunASR~1.4.3 \texttt{iic/SenseVoiceSmall}), \textbf{GLM-ASR-Nano-2512} (2.2B, \texttt{zai-org/GLM-ASR-Nano-2512}, BF16), and \textbf{FireRedASR2-AED} (1.1B, \texttt{FireRedTeam/FireRedASR2-AED}, FP16). For catalog scaling ($|C|\in\{500, 2{,}000, 10{,}000\}$), realistic tech, consumer, vehicle, AI-model, and phonetic-neighborhood distractors strictly disjoint from target strings are deterministically sampled (seed \texttt{20261217}) while holding retrieval weights ($0.72/0.28$) and Top-3 capacity fixed. For \textsc{PureCoinage-24}, candidate clips are localized using 9-second sliding windows scanned by SenseVoiceSmall and audited to confirm audible target mentions without filtering on unaided recognition difficulty.

\begin{table*}[t]
\centering
\footnotesize\renewcommand{\arraystretch}{1.14}
\begin{minipage}[t]{.492\textwidth}
\setlength{\tabcolsep}{1.4pt}
\begin{tabular*}{\linewidth}{@{\extracolsep{\fill}}lccrrr@{}}
\toprule
Name & Anchor & Earlier & $n$ & B & D\\
\midrule
OpenClaw & \href{https://openclaw.ai/blog/introducing-openclaw}{2026-01-29} & \na & 2 & 0 & 2\\
Clawdbot & \href{https://github.com/openclaw/openclaw/releases/tag/v2026.1.5}{2026-01-05} & \na & 2 & 0 & 1\\
Moltbot & \href{https://techcrunch.com/2026/01/27/everything-you-need-to-know-about-viral-personal-ai-assistant-clawdbot-now-moltbot/}{2026-01-27} & \na & 1 & 0 & 1\\
Gemini CLI & \href{https://blog.google/innovation-and-ai/technology/developers-tools/introducing-gemini-cli-open-source-ai-agent/}{2025-06-25} & \na & 1 & 0 & 1\\
Seedance & \href{https://seed.bytedance.com/en/blog/tech-report-of-seedance-1-0-is-now-publicly-available}{2025-06-11} & \href{https://craftium.ai/seedance-1-leads-video-generation-dreamina-release/}{2025-06-09} & 1 & 0 & 0\\
Nano Banana & \href{https://blog.google/products-and-platforms/products/gemini/updated-image-editing-model/}{2025-08-26} & \href{https://ai.codigital.co.jp/en/guides/ai-nano-banana-lmarena/}{2025-08-17} & 1 & 1 & 1\\
Lovart & \href{https://www.bilibili.com/video/BV1tqE9zaEq4/}{2025-05-19} & \href{https://www.36kr.com/p/3293157212604677}{2025-05-15} & 2 & 0 & 1\\
Manus & \href{https://www.infotech.com/research/assessing-manus-the-future-of-agentic-ai}{2025-03-06} & \href{https://www.youtube.com/watch?v=K27diMbCsuw}{2025-03-05} & 2 & 0 & 2\\
Windsurf & \href{https://news.ycombinator.com/item?id=42127882}{2024-11-14} & \na & 2 & 2 & 2\\
Hermes Agent & \href{https://nousresearch.com/releases}{2026-02-25} & \na & 1 & 1 & 1\\
DeepSeek R1 & \href{https://api-docs.deepseek.com/news/news1120/}{2024-11-20} & \na & 1 & 0 & 1\\
Kimi K2 & \href{https://simonwillison.net/2025/jul/11/kimi-k2/}{2025-07-11} & \na & 1 & 1 & 1\\
Antigravity & \href{https://blog.google/products/gemini/gemini-3/}{2025-11-18} & \na & 1 & 1 & 1\\
OpenCode & \href{https://opencode.ai/press}{2025-04-22} & \na & 1 & 1 & 1\\
Claude Code & \href{https://www.anthropic.com/news/claude-3-7-sonnet}{2025-02-24} & \na & 1 & 0 & 1\\
Claude Cowork & \href{https://techcrunch.com/2026/01/12/anthropics-new-cowork-tool-offers-claude-code-without-the-code/}{2026-01-12} & \na & 1 & 0 & 0\\
Sora 2 & \href{https://openai.com/index/sora-2/}{2025-09-30} & \href{https://www.wired.com/story/openai-launches-sora-2-tiktok-like-app/}{2025-09-29} & 1 & 1 & 1\\
Xiaomi YU7 & \href{https://www.thepaper.cn/newsDetail_forward_29601379}{2024-12-09} & \na & 2 & 0 & 2\\
Li Auto i8 & \href{https://www.autohome.com.cn/7727/0/0-0-1-1/}{2025-02-25} & \na & 2 & 1 & 2\\
NIO ES9 & \href{https://www.sipac.gov.cn/szgyyq/dthg202604/202604/e365b151febd440387219c4bec540409.shtml}{2026-04-09} & \href{https://www.autohome.com.cn/news/202510/1309986.html}{2025-10-27} & 1 & 0 & 1\\
Onvo L90 & \href{https://www.onvo.cn/news/20250604001}{2025-04-23} & \href{https://info.xcar.com.cn/202501/news_2079592_1.html}{2025-01-22} & 1 & 1 & 1\\
Shangjie H5 & \href{https://www.saicmotor.com/chinese/xwzx/mtbd/2025/62388.shtml}{2025-07-14} & \na & 3 & 0 & 2\\
Zhijie V9 & \href{https://www.cs.com.cn/ssgs/gsxw/202512/t20251209_6527400.html}{2025-12-09} & \href{https://news.zol.com.cn/1085/10850489.html}{2025-11-21} & 2 & 1 & 2\\
Wenjie M6 & \href{https://auto.cri.cn/20260203/c8e8edc0-bde8-4783-92c0-2fd6995db7ac.html}{2026-02-03} & \href{https://www.nbd.com.cn/articles/2025-09-05/4051002.html}{2025-09-05} & 2 & 2 & 2\\
Zeekr 9X & \href{https://www.autohome.com.cn/news/202504/1305606.html}{2025-04-23} & \href{https://www.autohome.com.cn/news/202503/1304553.html}{2025-03-10} & 2 & 0 & 2\\
\bottomrule
\end{tabular*}
\end{minipage}\hfill\begin{minipage}[t]{.492\textwidth}
\setlength{\tabcolsep}{1.4pt}
\begin{tabular*}{\linewidth}{@{\extracolsep{\fill}}lccrrr@{}}
\toprule
Name & Anchor & Earlier & $n$ & B & D\\
\midrule
Zunjie S800 & \href{https://www.xinhuanet.com/auto/20241127/8120f0a46cf64426aa2266fba0fa7065/c.html}{2024-11-26} & \href{https://m.cnmo.com/news/783768.html}{2024-11-18} & 2 & 2 & 2\\
Denza Z & \href{https://www.ithome.com/0/848/284.htm}{2025-04-23} & \na & 1 & 1 & 1\\
M5 Pro & \href{https://www.apple.com/newsroom/2026/03/apple-debuts-m5-pro-and-m5-max-to-supercharge-the-most-demanding-pro-workflows/}{2026-03-03} & \href{https://www.macrumors.com/2024/11/03/future-macbook-pro-rumors/}{2024-11-03} & 2 & 2 & 2\\
M5 Max & \href{https://www.apple.com/newsroom/2026/03/apple-debuts-m5-pro-and-m5-max-to-supercharge-the-most-demanding-pro-workflows/}{2026-03-03} & \href{https://www.macrumors.com/2024/11/03/future-macbook-pro-rumors/}{2024-11-03} & 2 & 2 & 2\\
Dimensity 9500 & \href{https://www.mediatek.com/press-room/mediatek-dimensity-9500-unleashes-best-in-class-performance-ai-experiences-and-power-efficiency-for-the-next-generation-of-mobile-devices?hs_amp=true}{2025-09-22} & \href{https://finance.sina.com.cn/tech/roll/2024-12-30/doc-inecfepc3794295.shtml}{2024-12-30} & 2 & 2 & 2\\
Xring O1 & \href{https://app.xinhuanet.com/news/article.html?articleId=81697db6-3c18-49c7-a319-2d1669def438}{2025-05-22} & \href{https://www.ithome.com/0/853/328.htm}{2025-05-15} & 2 & 1 & 2\\
DGX Spark & \href{https://investor.nvidia.com/news/press-release-details/2025/NVIDIA-Announces-DGX-Spark-and-DGX-Station-Personal-AI-Computers/}{2025-03-18} & \na & 2 & 1 & 2\\
RTX 5090 & \href{https://investor.nvidia.com/news/press-release-details/2025/NVIDIA/NVIDIA-Blackwell-GeForce-RTX-50-Series-Opens-New-World-of-AI-Computer-Graphics/default.aspx}{2025-01-06} & \href{https://www.ithome.com/0/720/013.htm}{2023-09-19} & 2 & 2 & 2\\
RX 9070 XT & \href{https://ir.amd.com/news-events/press-releases/detail/1238/amd-unveils-next-generation-amd-rdna-4-architecture-with-the-launch-of-amd-radeon-rx-9000-series-graphics-cards}{2025-02-28} & \href{https://www.ithome.com/0/819/460.htm}{2024-12-23} & 1 & 0 & 0\\
SD 8 Elite Gen 5 & \href{https://www.qualcomm.com/news/releases/2025/09/snapdragon-8-elite-gen-5--the-world-s-fastest-mobile-system-on-a}{2025-09-24} & \href{https://www.ithome.com/0/882/933.htm}{2025-09-15} & 2 & 2 & 2\\
A19 Pro & \href{https://www.apple.com/newsroom/2025/09/apple-unveils-iphone-17-pro-and-iphone-17-pro-max/}{2025-09-09} & \href{https://www.macrumors.com/2024/07/24/kuo-ultra-thin-iphone-17-specs/}{2024-07-24} & 1 & 1 & 1\\
A20 Pro & \href{https://www.apple.com/newsroom/2026/09/apple-debuts-iphone-18-pro-and-iphone-18-pro-max/}{2026-09-09} & \href{https://www.macrumors.com/2025/05/06/iphone-18-pro-seven-rumored-features/}{2025-05-06} & 1 & 1 & 1\\
MacBook Neo & \href{https://www.apple.com/newsroom/2026/03/say-hello-to-macbook-neo/}{2026-03-04} & \href{https://www.macrumors.com/2026/03/03/apple-accidentally-leaks-macbook-neo/}{2026-03-03} & 3 & 3 & 3\\
iPhone Air & \href{https://www.apple.com/newsroom/2025/09/introducing-iphone-air-a-powerful-new-iphone-with-a-breakthrough-design/}{2025-09-09} & \href{https://9to5mac.com/2024/08/12/iphone-air-iphone-slim-rumors/}{2024-08-12} & 2 & 2 & 2\\
AirPods Pro 3 & \href{https://www.apple.com/newsroom/2025/09/introducing-airpods-pro-3-the-ultimate-audio-experience/}{2025-09-09} & \href{https://www.macrumors.com/2024/08/27/airpods-pro-3-much-better-anc-rumor/}{2024-08-27} & 1 & 1 & 1\\
Osmo Nano & \href{https://www.youtube.com/watch?v=yECD9TzmW-A}{2025-09-23} & \href{https://www.techradar.com/cameras/action-cameras/dji-just-accidentally-leaked-its-new-osmo-nano-action-cam-and-it-looks-like-a-strong-insta360-rival}{2025-09-10} & 2 & 1 & 2\\
Switch 2 & \href{https://www.nintendo.co.jp/corporate/release/en/2025/250116.html}{2025-01-16} & \href{https://www.nintendolife.com/news/2024/09/rumour-supposed-switch-2-design-photos-and-specs-surface-online}{2024-09-18} & 2 & 2 & 2\\
Pura X View & \href{https://www.ithome.com/0/992/230.htm}{2026-08-20} & \na & 1 & 0 & 0\\
Mate XTs & \href{https://www3.xinhuanet.com/tech/20250905/62da5ad5d1574597a06b0ced7debaac5/c.html}{2025-09-04} & \href{https://www.ithome.com/0/878/283.htm}{2025-08-27} & 1 & 1 & 1\\
Ray-Ban Display & \href{https://about.fb.com/news/2025/09/meta-ray-ban-display-ai-glasses-emg-wristband/}{2025-09-17} & \href{https://www.uploadvr.com/meta-ray-ban-display-glasses-design-hud-wristband-clips-leak/}{2025-09-15} & 2 & 2 & 2\\
Luna Ultra & \href{https://news.insta360.com/lunaultra/}{2026-06-10} & \href{https://www.notebookcheck.net/Real-world-Insta360-Luna-Ultra-video-leaks-6x-zoom-Panda-color-variant-confirmed.1287132.0.html}{2026-05-01} & 2 & 2 & 2\\
Galaxy Z TriFold & \href{https://news.samsung.com/global/introducing-galaxy-z-trifold-the-shape-of-whats-next-in-mobile-innovation}{2025-12-02} & \href{https://www.androidauthority.com/galaxy-z-trifold-name-reveal-3578444/}{2025-07-17} & 3 & 1 & 3\\
OPPO Find N5 & \href{https://www.oppo.com/en/newsroom/press/find-n5-global-launch/}{2025-02-20} & \href{https://www.androidauthority.com/oppo-find-n5-display-crease-teaser-3523981/}{2025-02-06} & 2 & 1 & 2\\
Pocket 4 & \href{https://www.ithome.com/0/940/047.htm}{2026-04-16} & \href{https://www.techradar.com/cameras/video-cameras/the-dji-osmo-pocket-4-just-leaked-again-and-a-launch-could-be-happening-any-day}{2025-11-29} & 2 & 1 & 1\\
\bottomrule
\end{tabular*}
\end{minipage}
\caption{\textbf{Evidence dates and recognition by name.} Click the dates to open the sources. Anchor is the original calendar date. Earlier gives an alternative observation found in the follow-up audit. A dash means no change. $n$ counts designated positive clips, B counts unaided hits and D counts daily three-candidate hits for Qwen3-ASR-1.7B. Display names for Chinese products are shortened or romanized. Scoring uses the original registered strings.}\label{t:catalog}
\end{table*}

\lead{Calendar replay}
We cache one decode per distinct pair of audio and nonempty prompt within a model. An empty selective prompt reuses the first pass. The two policies share identical pairs where possible. This requires 255, 261 and 255 second-pass decodes for 1.7B, 0.6B and Turbo, respectively, including fixed-lag checks. The four periods have $1+7+30+90=128$ origins, or 768 model--policy--origin evaluations. An independent implementation computes the most recent refresh by integer division and separately averages clip outcomes over catalog ages. We check eligibility, rank order, audio digests and request-to-result coverage before aggregation.

\lead{Prompt handling}
The phonetic ranker converts Han text via \texttt{pypinyin} (\texttt{lazy\_pinyin}, tone-stripped) and Latin runs via \texttt{jellyfish.metaphone} (preserving digits), scoring normalized Levenshtein similarity via \texttt{rapidfuzz} over windows whose length is between 0.44 and 1.85 times that of the normalized name. It rounds scores to four decimals, breaking ties by case-folded spelling. Selected candidates are joined with a comma and space (\texttt{", ".join(candidates)}) and passed directly into the Qwen3-ASR system-prompt context field (or Whisper decoder \texttt{initial\_prompt} / SeACo-Paraformer space-separated \texttt{hotword} argument). The title rule groups up to four adjacent alphanumeric runs. It drops generic singletons such as \term{AI} or \term{review} and can attach two preceding Han characters when a span contains digits or is one letter long. The rule has no access to targets or reference text.

The fallback guard counts word-like and Han units. Retry length must be between $0.6L$ and $1.6L+2$, where $L$ is first-pass length. No prompted entry present may disappear, no entry may exceed the larger of its original count and one, and at least one missing entry must be added. The original guard uses canonical strings under separator and case folding. On 0.6B the title-first review policy retains 79/80 without guarding, falls to 61/80 with that guard, and recovers to 77/80 when registered numeric forms also count during acceptance.

\lead{Transcript counting}
For a name with several acceptable forms we take the maximum match count across forms in a clip. This can undercount repetitions mixing several spellings. We apply no word-time alignment. Exact form requires a literal match of the registered spelling after Unicode normalization with Latin boundaries. On the 34 Chinese review clips without an uncertainty flag, the 1.7B MER changes from 6.85\% to 3.67\% with title spans, compared with 11.91\% to 8.81\% on all 109.

\section{Fixed delays and token budgets}\label{a:budget}
The initial selective runs varied a constant $d$ in Eq.~\ref{eq:lag}. With a fixed 30-day delay, every one of the first 30 days lacks the target. A 30-day periodic schedule instead has a mean catalog age of 14.5 days under uniform origins. We record these interventions separately (\tab{t:lags}).

\begin{table}[ht]
\centering\tablefont
\begin{tabular*}{\linewidth}{@{\extracolsep{\fill}}lrrrr@{}}
\toprule
Admission & Turbo & 0.6B & 1.7B & 1.7B retries\\
\midrule
Background &39&34&44&51\\
90 days &45&44&51&60\\
30 days &50&49&56&65\\
7 days &51&54&60&67\\
Immediate &56&69&66&81\\
\bottomrule
\end{tabular*}
\caption{\textbf{Fixed admission delay.} Hits out of 80 in independently batched selective runs. Background means only the 112 static entries are available.}\label{t:lags}
\end{table}

\lead{Equal token totals}
In a post hoc reweighting we set the number of retries for each list length to the smaller count in the two arms. We consider every pair of eligible subsets with equal total raw prompt tokens. A dynamic program counts subsets by cardinality and token sum. Excluding one request at a time gives its marginal inclusion probability. A skipped request takes the first-pass transcript. Expected hit counts use these inclusion probabilities without selecting on outcomes.

For 1.7B, immediate and 30-day delayed arms each retain 18, 21 and 25 retries of lengths one, two and three. Both process 135 slots and equal prompt token totals within each pair (507--515). Expected hits rise from 55.74 to 62.85 out of 80, a gain of 8.88 points [2.73, 15.39]. The analogous gain over a fixed seven-day delay is 3.58 points [$-1.11$, 8.82]. These counterfactual means condition on the original inclusion probabilities. They need not represent equal audio duration or GPU cost.

\lead{Batch sensitivity}
Re-evaluating identical prompts in different batch groupings changes one designated hit in seven of the twelve model-by-lag comparisons, and none in the other five. For example, 1.7B yields 56/80 at 30 days in the original run and 57/80 in the cached selective replay. We keep each comparison within one batching scheme. The full arm in the paired deletion check reproduces all three permissive daily totals. The 1.7B exact count is 64 there and 63 in the periodic run.

\section{Supplementary experimental settings}\label{a:other}
\lead{Synthetic test}
The probe uses \href{https://huggingface.co/onnx-community/Kokoro-82M-v1.0-ONNX/tree/1939ad2a8e416c0acfeecc08a694d14ef25f2231}{Kokoro-82M v1.0 ONNX} with four voices, \texttt{af\_heart}, \texttt{am\_michael}, \texttt{bf\_emma} and \texttt{bm\_george}. The two frames are \emph{I tried [name] this morning.} and \emph{Have you read about [name] yet?} We resample 24\,kHz speech to 16\,kHz and pad by 150 and 200\,ms at the start and end. The 512 clips total 1,262.82 seconds. The assignment and ordering seed is 12142026. Each refreshed list retains incumbent positions. The control topic is three positions later modulo eight. For synthesis and the five topic conditions we use a Google Colab Tesla T4, CUDA execution for synthesis, and batch size 24 with a limit of 64 generated tokens.

\lead{Adapter case}
The three training publishers differ from evaluation publishers. The low-rank update affects query, value and output projections of the language model (1,261,568 trainable parameters, rank 4, scaling parameter 8). Four passes over the six clips give 12 optimizer steps at a learning rate of $10^{-4}$.

\lead{Provenance examples}
The \href{https://openclaw.ai/blog/introducing-openclaw}{OpenClaw announcement} grounds \fig{f:design} and documents a new use of a name also found in an \href{https://cgit.freebsd.org/ports/log/games/openclaw/}{older software project}. The \href{https://news.samsung.com/global/introducing-galaxy-z-trifold-the-shape-of-whats-next-in-mobile-innovation}{Samsung announcement} and a \href{https://www.bilibili.com/video/BV1UB2QB3Eum/}{review excerpt} ground the \term{Galaxy Z TriFold} anchor, while the \href{https://www.thepaper.cn/newsDetail_forward_29601379}{YU7 naming report} illustrates why the catalog can precede commercial availability. The sensitivity analysis retains the original anchors alongside earlier reporting.

\section{Interpreting the chronology}\label{a:evidence}
Table~\ref{t:catalog} lists the actual eligibility choices in the simulation. The original dates mix announcements, public demonstrations, release tags and other dated observations. The follow-up search accepted a reported or proposed spelling if the report tied it to the product. Moving a date earlier is an optimistic assumption about the accuracy of prerelease information. A dash only records that we did not change the anchor. It does not rule out a prior mention.

We chose a proxy day within the month on the \term{OpenCode} press page. Another project used the same name. The review of \term{Lovart} is itself the source for its initial date, and moving the date to the earlier report removes that dependency. A post late at night in one time zone can have the next day's date elsewhere. We therefore also test admission the next calendar day.

\lead{A check on uncertainty}
Each recording contributes one change averaged over phases. Treating 30 offsets as independent recordings would inflate the sample size. We bootstrap by name or by producer. The 80 positives cover 49 names and 67 producers. Excluding same-day uploads leaves 61 clips, 42 names and 50 producers. In this subset the 1.7B producer intervals for daily refresh are [1.72, 15.41] points over 30-day refresh and [0.00, 8.93] over weekly refresh. These intervals omit uncertainty in the dates.

\lead{Real recordings and source selection}
The 32 non-AI names come from publishers disjoint from the AI group. On 58 positives from those three domains, the 1.7B daily advantage over 30 days remains 8.33 points [1.97, 15.18] with three candidates. In the Chinese archive, restricting to the 118 brand opportunities with publisher transcript or subtitle provenance changes matched spelling versus phonetic hits from 57 to 66. Only 13 opportunities have no flagged group overlap with either earlier evaluation or training-candidate lists. Both rankers hit four of these. An unselected prospective replication remains necessary.

\section{Audiobook protocol and checks}\label{a:reading}
We obtained the two LibriSpeech test archives from \href{https://www.openslr.org/12/}{OpenSLR 12} and matched their published digests before decoding. We retain speaker, chapter and utterance identifiers. We did not select examples using baseline errors. For each prefix we remove any previous copy of an eligible word, insert it at the front, then evict the oldest item if necessary. The blockwise list remains empty during the first eight utterances. Our per-utterance list reaches 5,341 clips, compared with 4,168 for blockwise updates. This comparison includes the effect of a longer cold start and unequal prompting rates.

We select distractors from the top 80,000 English entries filtered by the same length and frequency rules and restricted to ASCII. A seeded permutation and a hash of chapter and word determine the starting index. We skip entries already in the true list or used as distractors for another slot. Both lists supply 40,521 entries in aggregate. The distractor list happens to include three current rare words and no recurring targets.

\lead{Transcript normalization}
We fold Latin case, normalize apostrophes and tokenize into alphabetic runs with internal apostrophes and separate digit runs. Numbers remain as transcribed. We count substitutions, insertions and deletions on the complete token sequence. A hit on a rare word requires that token somewhere in the utterance. This measure does not pretend to locate a word in time. A hypothesis can contain the correct token while introducing a second error elsewhere.

\lead{Inference}
The cloud worker uses an A100 with 40\,GB of memory, greedy BF16 generation and SDPA. It batches up to 80 utterances by length and caps each hypothesis at 160 generated tokens. A missing prompt reuses the unaided decode. If a blockwise or predicted list exactly matches the immediate reference list, we reuse the latter decode. All other cases are decoded anew. Different batch shapes can change individual strings.

\lead{Independent checks}
The 5,559 recorded FLAC file digests are distinct. An independent evaluator replayed prefix lists, including their order, reconstructed the negative control, recomputed Levenshtein distance and matched the counts for every speaker. Across both systems, 45,406 new decodes and 10,184 reused outputs cover 55,590 utterance--condition records. No output in these conditions reached the token limit without an end marker.

\lead{Sensitivity to text conventions}
An additional pass used the Whisper English text normalizer distributed with Transformers, with a 1,739-entry English spelling map from FunASR. Applied symmetrically to predictions and references, this produces 105,909 reference tokens (\tab{t:normal}). Only the scores change. The prompts remain exactly those of the original run.

\begin{table}[ht]
\centering\tablefont
\begin{tabular*}{\linewidth}{@{\extracolsep{\fill}}lrrrr@{}}
\toprule
&\multicolumn{2}{c}{0.6B}&\multicolumn{2}{c}{1.7B}\\
\cmidrule(lr){2-3}\cmidrule(l){4-5}
History & Main & Norm. & Main & Norm.\\
\midrule
None &3.511&3.334&2.788&2.512\\
Distractor &3.533&3.369&2.828&2.540\\
Predicted &3.473&3.302&2.751&2.484\\
Blockwise &3.378&3.206&2.644&2.399\\
Immediate &3.345&3.174&2.622&2.371\\
\bottomrule
\end{tabular*}
\caption{\textbf{Effect of normalization.} WER (\%) on both test splits. Norm.\ expands or standardizes multiple written conventions before alignment.}\label{t:normal}
\end{table}

For 1.7B, immediate reference history reduces normalized WER by 0.141 points [0.078, 0.211] relative to no history and 0.028 [$-0.008$, 0.065] relative to the eight-utterance cycle. Analogous reductions for 0.6B are 0.160 [0.093, 0.232] and 0.031 [$-0.007$, 0.069]. This convention changes absolute WER appreciably. The evidence for a WER advantage over blockwise history remains weak.

\questionhead{Which words drive the gain?}
The recurring set contains 818 distinct word types. Resampling word types in place of speakers gives an 8.14-point improvement [6.03, 10.29] for immediate reference history over no history on 1.7B. Equal weighting of types reduces the estimate to 4.95 points [3.68, 6.30]. For 0.6B the same estimates are 8.41 [6.08, 10.96] and 5.68 [4.18, 7.25]. Frequently repeated types contribute disproportionately to the aggregate gain.

\lead{History disagreements}
To identify a one-slot contrast, we align the ordered predicted and reference lists by position without reordering. We retain pairs of equal length with precisely one mismatch, then require that only the corrected candidate occurs in the current reference. We do not require the two strings to be edit neighbors. The 0.6B comparison has 1,012 one-slot mismatches, 36 of which meet the current-reference condition. The current reference word is recovered in 28, one and five cases with corrected, predicted and no history, respectively. The corresponding disagreement sample for 1.7B is different. The example in \fig{f:memory} comes from utterances \texttt{1995-1836-0006} and \texttt{1995-1836-0009}.

\section{Prompts and optimization}\label{a:factor}
\lead{Real product lists}
Every item in the following lists starts with the word \term{iPhone}. For set A the four suffixes in order are (Duo or Lite), Fold, (12 or 24), 22. For set B they are (Duo or Ultra), Flex, (12 or 25), 23. We also reverse the complete order. Items are separated by a comma and a space. These are experimental alternatives and need not be marketed devices. The resulting prompts use 15 raw Qwen tokens or 11 Whisper tokens including a leading space. Neither length includes the full decoder template.

The 87 recordings comprise the original 79 and eight auxiliary clips. The three frozen recognizers independently make $87\times17=1{,}479$ decodes each, using the same order and batch size 12. Qwen uses a 224-token limit and Turbo a maximum sequence length of 448. We count full names, folding case and separators and allowing digit, English word and registered Mandarin number forms for Twelve. We include one 1.7B output that reached its token limit on a list with neither name. Reverting it to the unaided transcript does not change the primary Duo comparison. The Turbo implementation does not expose an end marker. The triple of mean false counts on the 22 fragment controls with both names supplied is 0.25, 1 and 0 for Turbo, 0.6B and 1.7B, respectively.

\lead{Synthetic lists}
For the factorial experiment we decode the 512 clips again on an A100 with BF16, SDPA and batches of 64. The new unaided runs recover 188 and 219 names for 1.7B and 0.6B respectively, compared with 187 and 214 in the topic experiment. For each checkpoint nine of the 512 hit decisions change between runs. The environment and batch configuration vary together. We use within-run baselines throughout.

For each pair we sample 16 of the 31 other pairs without replacement and split them into two groups of eight. We sample one member per outside pair. Within each group, two of these eight fillers serve as substitutes. We randomly permute the slots once per group and retain that permutation under all four substitutions. The list is reversed as a whole in the order control. The seed is 141226. The two appearances of a word pair in the design exchange which slot counts as target according to the spoken name. We hold the number of entries fixed, although the tokenizer can split a replacement differently.

\lead{Small updates on synthetic pairs}
We randomly permute the 32 pair indices and split alternate indices into two sets. A random bit per pair selects a member and its complement selects the other, giving four assignments (seed 20261214). With seeds 1214 and 1215 we initialize rank-four LoRA adapters on query, value and output projections of the language decoder. We use scaling parameter 8, no dropout, four epochs of eight minibatches, batch size four, AdamW at $10^{-4}$, weight decay 0.01 and gradient norm limit 1. The loss covers the assistant response, including the English language prefix, with no extra name weights. The comparisons hold training size fixed but also change the other names in the training set. The intervals condition on the assignments and two optimization seeds.

\section{Additional recordings and label checks}\label{a:new}
\begin{figure*}[t]
\centering
\includegraphics[width=\linewidth]{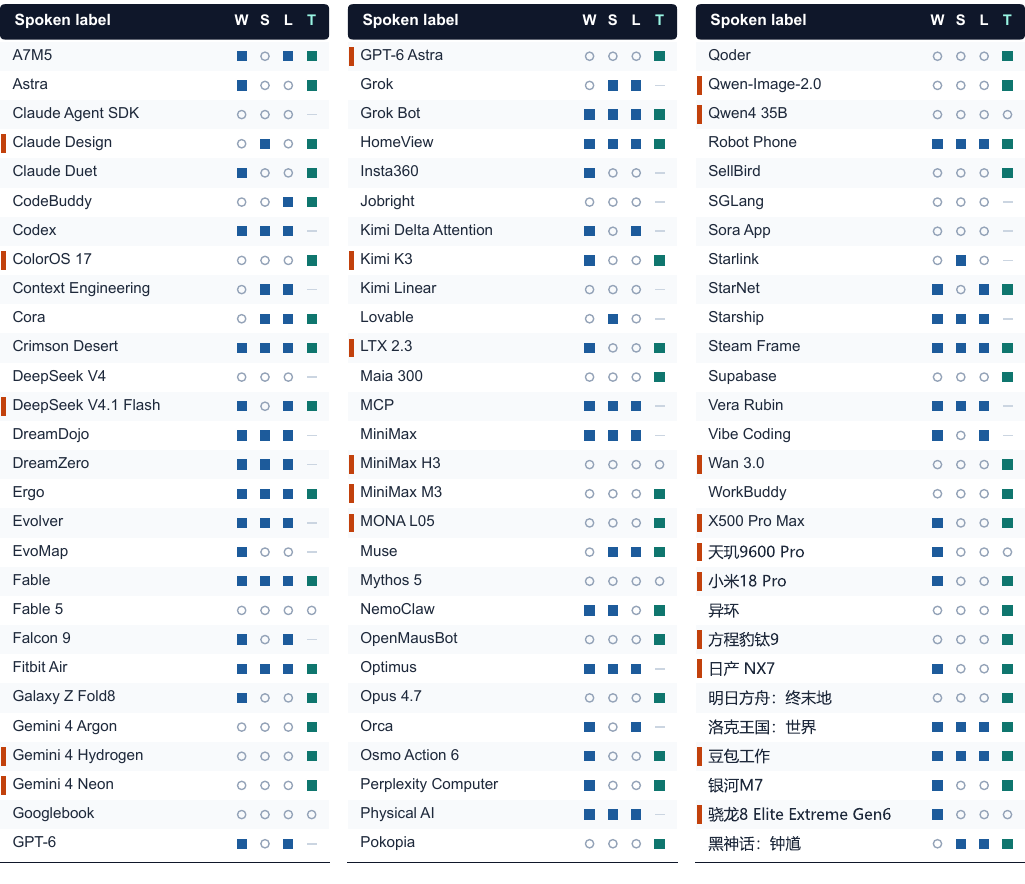}
\caption{\textbf{The 84 additional labels.} A filled square denotes a folded hit and an open circle a miss. W, S and L use the first sampled recording per name without a prompt for Turbo, 0.6B and 1.7B. T uses the first \emph{public} observation with its raw title and 1.7B. A dash indicates no public recording. Red ticks identify the 21-name date screen. Short and full forms can refer to the same underlying entity.}\label{f:roster}
\end{figure*}

\lead{Sampling}
The Mandarin AI panel adds 21 positives across 19 terms, plus four controls. The second video panel adds 23 positives across 19 names, one in English. The English podcasts supply 35 positives across 20 names, plus 11 controls. One public spelling recurs across languages. The additional Mandarin archive contributes 52 positives covering 29 names and 13 controls. Single clips account for 41 of 57 public names and 45 of 84 overall (\fig{f:roster}).

\lead{Provenance}
We checked 12,561 within-set pairs and 67,893 pairs against 427 earlier clips. No PCM digest or same-source time span repeats. No candidate in a spectral or endpoint screen reached 0.60 absolute waveform correlation. Edited repeats may escape detection. Of 159 clips, 128 use new sources and 50 use new publisher labels. Nine archive episodes recur with disjoint windows.

\lead{Sensitivity}
Excluding 14 public positives flagged for voice uncertainty leaves 50 names. For 1.7B, unaided and raw-title recall average 34.3\% and 86.0\%. Restricting to previously unsampled publishers leaves 42 public positives across 36 names and gives 43.1\% and 90.3\%. Publishers can share voices.

\lead{A stricter date screen}
Of 21 terms with evidence dated February or later and no earlier match in the limited search, only eight retain an August or later date once we check earlier reporting. The August boundary follows both July Qwen weight snapshots. This screen accepts dated previews, reports and short model names. Mutable pages, earlier aliases and missing results can change membership. One February date for Xiaomi comes from an indexed excerpt only. 

\begin{table}[t]
\centering\tablefont
\begin{tabular*}{\linewidth}{@{\extracolsep{\fill}}lrrrr@{}}
\toprule
Clip and label & Date & W & S & L\\
\midrule
bt001 NX7 &08-07&11&00&01\\
bt140 Elite Extreme &08-21&11&00&00\\
ba004 Doubao Work &08-24&11&11&11\\
ba007 GPT-6 Astra &09-02&01&00&01\\
ba001 DeepSeek Flash &09-09&11&00&11\\
ba005 Hydrogen &11-10&00&00&01\\
ba000 Neon &11-17&01&01&01\\
ba006 Qwen4 35B &12-04&00&00&00\\
\bottomrule
\end{tabular*}
\caption{\textbf{Eight dates after July.} Each pair gives folded hits without and with the raw title, in that order. W is Turbo, S and L are 0.6B and 1.7B. Labels are shortened here only. Dates are selected public attestations in 2026.}\label{t:eight}
\end{table}

The eight clips span seven families. In \tab{t:eight}, the 1.7B model improves from two to six hits, while Turbo improves from four to six. The two systems fail on different names. Their title-assisted scores each become seven with aliases. The 0.6B model moves from one to two folded hits, yet accepts all eight with aliases under titles. Each name has just one clip.

\lead{Protocol details}
We fix the name order with seed 20261214 and rotate the replaced position modulo eight. Distractors exclude names from the same family and direct folded substrings of the target in either direction. Other distractors can share a family. Controls score only the assigned name. We lack the exhaustive references needed for WER or full KER. Exact matches use original case and separators. The primary rule normalizes Unicode compatibility, case, spaces, colons and selected hyphens, with ASCII alphanumeric boundaries on Latin letters and digits. Unlisted punctuation or inflection can break a match.

Raw titles collapse whitespace and use up to 100 characters. We rotate source titles within language with a fixed seed. The follow-up applies Unicode compatibility normalization and tests the visible and masked forms on the restricted batch. For 1.7B, two of 70 positive decisions change between the raw and normalized visible runs, so all span contrasts use the paired reruns. A full-title echo is detected by alphanumeric containment. We bootstrap paired family means 10,000 times. Families group related products conservatively but cannot remove publisher dependence.

\lead{One project}
We use the constant topic list \term{OpenAI}, \term{ChatGPT}, \term{DeepSeek} and the rivals \term{OpenCloud}, \term{Cloudbot}, \term{Moltbook}. The six entries in order are \term{OpenCloud}, \term{OpenClaw}, \term{Clawdbot}, \term{Cloudbot}, \term{Moltbook} and \term{Moltbot}. Both six-entry variants and their reversals have 23 raw Qwen tokenizer pieces. Public intervals resample publishers. The archive uses an earlier GLM-ASR transcript index with approximate spellings. None of the tested systems selects the clips.

A listening pass on the 86 archive positives identifies 63 glide-like endings resembling the vowel of \emph{cloud}, 19 sustained \emph{aw}-like endings and four rounded endings. With the three project names, 1.7B gets 54 of 63 and 19 of 19 in the two largest groups. With six entries it gets 6 and 7.5 respectively. Removing episode LE04 leaves only three sustained instances. We therefore make no accent attribution from those labels.

\lead{L2-ARCTIC}
We use the \href{https://psi.engr.tamu.edu/l2-arctic-corpus/}{corpus by Zhao et al.} via a \href{https://huggingface.co/datasets/chikingsley/l2-arctic-release-v5.0/tree/cc02fd37197966e5de11ad737f7affd577c61992}{pinned release mirror} under \href{https://creativecommons.org/licenses/by-nc/4.0/}{CC BY-NC 4.0}. We derived normalized word sequences, positions and event counts from the supplied annotations. Word tiers agree with the normalized reference on 3,582 clips. We assign phone events by midpoint. This omits 118 additions and one substitution outside word spans. We require an unambiguous tier, at least one phone, and an alphabetic word of four or more letters occurring once in its script. We use English large-list bins from wordfreq 3.1.1 with out-of-list forms assigned zero. Filler frequencies range from 2.7 to below 4. The full WER score lowercases Latin words, preserves internal apostrophes and splits digit sequences, without converting between numbers and words. We recompute the fixed effects with each reader held out and multiply the resulting jackknife standard error by 2.069 for approximate intervals.

\begin{table}[t]
\centering\tablefont
\begin{tabular*}{\linewidth}{@{\extracolsep{\fill}}lrr@{}}
\toprule
New evaluation & Recordings & Decodes\\
\midrule
Breadth and lists &159&2,385\\
Raw and rotated titles &94&564\\
Matched title spans &83&498\\
Fixed project lists &221&5,967\\
Competitor and repeat &221&1,326\\
Scripted English &3,599&11,854\\
Cross-arch.\ \& 10k scaling &451&2,847\\
\textsc{PureCoinage-24} (8 models) &61&915\\
\midrule
Total &\na&26,356\\
\bottomrule
\end{tabular*}
\caption{\textbf{Extended and cross-architecture decoding.} Rows overlap in recordings. Each prompt order, catalog scale, and repeated unaided run counts as a decode. No model parameters change.}\label{t:newwork}
\end{table}
\tab{t:newwork} summarizes the decode totals across the breadth, project-name, L2-ARCTIC, cross-architecture, 10k-catalog scaling, and \textsc{PureCoinage-24} runs. The RTX 3080 reruns use the same libraries. Batch caps are 12 for the project archive, 48 for read speech and 32 otherwise. Qwen token limits are 112 for read speech and 224 for names.

\section{Accounting for repeated decodes}\label{a:work}
\begin{table}[ht]
\centering\tablefont
\begin{tabular*}{\linewidth}{@{\extracolsep{\fill}}lrr@{}}
\toprule
Additional experiment & Evaluations & New decodes\\
\midrule
Real product lists &4,437&4,437\\
Synthetic lists &17,408&17,408\\
Acoustic masking &10,240&10,240\\
Held-out adapter tests &2,304&2,304\\
Audiobook histories &55,590&45,406\\
One in four &22,236&2,335\\
Two history filters &11,118&5,298\\
\midrule
Total &123,333&87,428\\
\bottomrule
\end{tabular*}
\caption{\textbf{Extended evaluation decode accounting.} Reusing a prediction for the same clip and ordered prompt saves a decode. Each row includes only the conditions newly evaluated in that experiment. Repeated requests do not increase the number of independent speakers, products or recordings.}\label{t:work}
\end{table}

In \tab{t:work}, the real product row includes eight supplementary recordings. The masking row excludes the clean conditions taken from the synthetic lists. The adapter tests count the baseline once per prompt and recording. In the final row, agreement requires 2,764 new decodes and the random control requires 2,534. No new audiobook history run reached the 160-token limit. The two new speech studies and the cross-architecture extensions are counted separately in Appendix~\ref{a:new}. These totals exclude the earlier calendar, archive, product adaptation and five-condition synthetic runs.

\lead{Reanalysis}
The replication package separates transcript-level scoring of public and synthetic speech from count-level checks on the other sources. It includes candidate lists, ordered histories, model revisions, training assignments, prediction hashes and per-cluster statistics. The public-speech checks can be repeated without generating new transcripts. Repeating recognition on the reviews requires separate access to the corresponding recordings.

\lead{Scope of the audit}
The package verifies clip hashes where audio is available and uses recorded digests for the other sources. It preserves the optimization settings, parameter digests and outputs of the synthetic adaptation experiment. It does not contain deployable adapter weights. Matching scores do not verify the transcript against the original speech.

\questionhead{Which counts are independent?}
The two topic roles share a spelling pair. Each real product clip contributes four list variants per cell. Each audiobook speaker can contribute many chapters. The unit for uncertainty follows the source of variation in each comparison.

\end{document}